\documentclass{article}
\usepackage{iclr2027_conference,times}

\usepackage{amsmath,amsfonts,bm}

\def\eqref#1{equation~\ref{#1}}
\def\Eqref#1{Equation~(\ref{#1})}

\def\1{\bm{1}}

\DeclareMathAlphabet{\mathsfit}{\encodingdefault}{\sfdefault}{m}{sl}
\SetMathAlphabet{\mathsfit}{bold}{\encodingdefault}{\sfdefault}{bx}{n}

\usepackage{amsmath,amssymb,amsthm}
\usepackage{algorithm}
\usepackage[noend]{algpseudocode}
\usepackage{enumitem}
\usepackage{hyperref}
\usepackage[most]{tcolorbox}
\usepackage[normalem]{ulem}
\usepackage{url}
\usepackage[table]{xcolor}
\usepackage{graphicx}
\usepackage{booktabs}
\usepackage{listings}
\usepackage{makecell}
\usepackage{multirow}

\definecolor{tabshadow}{RGB}{237,244,249}
\definecolor{promptbg}{RGB}{248,248,248}
\definecolor{promptrule}{RGB}{220,220,220}
\definecolor{nlframe}{RGB}{72,111,178}
\definecolor{nlback}{RGB}{246,249,255}
\definecolor{formalframe}{RGB}{201,132,45}
\definecolor{formalback}{RGB}{255,250,240}
\definecolor{bridgeframe}{RGB}{154,93,154}
\definecolor{bridgeback}{RGB}{253,247,253}
\definecolor{proofframe}{RGB}{64,145,91}
\definecolor{proofback}{RGB}{246,252,247}
\definecolor{treeframe}{RGB}{42,132,143}
\definecolor{treeback}{RGB}{244,252,252}

\newtcolorbox{nlproblem}[1][Natural-language problem]{
  enhanced jigsaw,breakable,title={#1},
  title after break={#1 \textnormal{(continued)}},
  colback=nlback,colframe=nlframe,
  colbacktitle=nlframe,coltitle=white,
  fonttitle=\bfseries\small,fontupper=\small,
  boxrule=0.45pt,arc=1.2mm,
  left=1.2mm,right=1.2mm,top=0.8mm,bottom=0.8mm,
  toptitle=0.55mm,bottomtitle=0.55mm,
  before skip=0.55em,after skip=0.65em
}

\newtcolorbox{formalizationbox}[1][Grounding autoformalization]{
  enhanced jigsaw,breakable,title={#1},
  title after break={#1 \textnormal{(continued)}},
  colback=formalback,colframe=formalframe,
  colbacktitle=formalframe,coltitle=white,
  fonttitle=\bfseries\small,fontupper=\small,
  boxrule=0.45pt,arc=1.2mm,
  left=1.2mm,right=1.2mm,top=0.8mm,bottom=0.8mm,
  toptitle=0.55mm,bottomtitle=0.55mm,
  before skip=0.55em,after skip=0.65em
}

\newtcolorbox{semanticbridgebox}[1][Accepted semantic bridge]{
  enhanced jigsaw,breakable,title={#1},
  title after break={#1 \textnormal{(continued)}},
  colback=bridgeback,colframe=bridgeframe,
  colbacktitle=bridgeframe,coltitle=white,
  fonttitle=\bfseries\small,fontupper=\small,
  boxrule=0.45pt,arc=1.2mm,
  left=1.2mm,right=1.2mm,top=0.8mm,bottom=0.8mm,
  toptitle=0.55mm,bottomtitle=0.55mm,
  before skip=0.55em,after skip=0.65em
}

\newtcolorbox{proofsearchbox}[1][Proof-obligation-guided bridging]{
  enhanced jigsaw,breakable,title={#1},
  title after break={#1 \textnormal{(continued)}},
  colback=proofback,colframe=proofframe,
  colbacktitle=proofframe,coltitle=white,
  fonttitle=\bfseries\small,fontupper=\small,
  boxrule=0.45pt,arc=1.2mm,
  left=1.2mm,right=1.2mm,top=0.8mm,bottom=0.8mm,
  toptitle=0.55mm,bottomtitle=0.55mm,
  before skip=0.55em,after skip=0.65em
}

\newtcolorbox{treecomparisonbox}[1][Entailment-tree comparison]{
  enhanced jigsaw,breakable,title={#1},
  title after break={#1 \textnormal{(continued)}},
  colback=treeback,colframe=treeframe,
  colbacktitle=treeframe,coltitle=white,
  fonttitle=\bfseries\small,fontupper=\small,
  boxrule=0.45pt,arc=1.2mm,
  left=1.2mm,right=1.2mm,top=0.8mm,bottom=0.8mm,
  toptitle=0.55mm,bottomtitle=0.55mm,
  before skip=0.55em,after skip=0.65em
}

\lstdefinestyle{prompt}{
  backgroundcolor=\color{promptbg},
  basicstyle=\ttfamily\footnotesize,
  breaklines=false,
  breakautoindent=false,
  breakindent=0pt,
  columns=fullflexible,
  keepspaces=true,
  showstringspaces=false,
  literate={∀}{{$\forall$}}1 {∃}{{$\exists$}}1 {¬}{{$\neg$}}1
           {∧}{{$\land$}}1 {∨}{{$\lor$}}1 {⊕}{{$\oplus$}}1
           {→}{{$\rightarrow$}}1 {↔}{{$\leftrightarrow$}}1,
  frame=single,
  rulecolor=\color{promptrule},
  framerule=0.25pt,
  framesep=0.45em,
  framexleftmargin=0.3em,
  framexrightmargin=0.3em,
  xleftmargin=0.15em,
  xrightmargin=0.15em,
  aboveskip=0.6em,
  belowskip=0.6em,
  captionpos=t
}

\newtheorem{theorem}{Theorem}

\newcommand{\symbqa}{X}
\newcommand{\symbPre}{\mathbb{P}}
\newcommand{\symbpre}{p}
\newcommand{\symbhyp}{q}
\newcommand{\symbAutofm}{F}
\newcommand{\symbPF}{\mathcal{P}}
\newcommand{\symbpf}{\mathfrak{p}}
\newcommand{\symbHF}{\mathfrak{q}}
\newcommand{\symbSymTab}{\mathcal{T}}
\newcommand{\symbSolver}{\mathcal{S}}
\newcommand{\symbgoal}{\mathfrak{g}}
\newcommand{\symbBridge}{\mathcal{B}}
\newcommand{\symbbridge}{\mathfrak{b}}
\newcommand{\symbterm}{\mathfrak{e}}
\newcommand{\symbInst}{\mathcal{I}}
\newcommand{\symbinst}{\mathfrak{i}}
\newcommand{\symbAncestor}{\mathcal{A}}
\newcommand{\symbobligation}{\mathfrak{o}}

\title{Let Solvers Reason and Models Understand: Proof-Obligation-Guided Bridging}

\author{%
  \begin{minipage}[t]{\dimexpr\textwidth-2\tabcolsep\relax}
    \centering\normalfont
    \textbf{Huan Sun}\textsuperscript{1},\,
    \textbf{Zhongyu Huang}\textsuperscript{1},\,
    \textbf{Chaozhuo Li}\textsuperscript{3},\,
    \textbf{Zhekai Chen}\textsuperscript{1,2} \\[0.3em]
    \textbf{Youbang Sun}\textsuperscript{1,2},\,
    \textbf{Chaochao Lu}\textsuperscript{1},\,
    \textbf{Xia Hu}\textsuperscript{1} \\[0.65em]
    {\small
      \textsuperscript{1}Shanghai Artificial Intelligence Laboratory \quad
      \textsuperscript{2}Tsinghua University \\[0.2em]
      \textsuperscript{3}Beijing Academy of Artificial Intelligence
    }
  \end{minipage}%
}

\iclrfinalcopy
\begin{document}

\maketitle
\lhead{}
\renewcommand{\headrulewidth}{0pt}
\begin{abstract}
Neuro-symbolic approaches aim to combine the flexible language understanding of neural models with the rigorous reasoning of symbolic solvers.
These approaches typically use a large language model~(LLM) to translate the problem expressed in natural language~(NL) into formal representations and a symbolic solver to reason over these representations.
However, even when individual NL statements are faithfully formalized, their semantically related expressions may still be mapped to symbolically unrelated predicates, leading to failures in downstream symbolic reasoning.
To overcome this challenge, we propose \emph{Proof-Obligation-Guided Bridging}~(POGB).
During autoformalization, POGB maintains a grounding table that records the NL semantic grounding for each formal element.
When the solver encounters an unresolved proof obligation, POGB identifies candidate semantic bridges and uses an LLM to evaluate them against the recorded grounding information, thereby recovering semantic relations missing from the formal representations.
This design keeps all logical reasoning under the solver's control while restricting the LLM's role to autoformalization and the evaluation of candidate semantic bridges.
By letting solvers reason and models understand, POGB leverages their complementary strengths to advance neuro-symbolic integration.
Theoretical analysis proves the soundness of POGB, and extensive experiments on diverse logical reasoning benchmarks demonstrate its superior performance.
\end{abstract}

\section{Introduction}
\label{sec:intro}

Large language models~(LLMs) are advancing rapidly and have demonstrated strong capabilities in understanding complex natural language~(NL)~\citep{wang2024mmlu} and exploiting broad commonsense knowledge~\citep{bian2024chatgpt}.
However, since their outputs are generated through probabilistic prediction, their reasoning is not guaranteed to be logically valid: they may fabricate unsupported premises~\citep{qiu2026pause}, confuse cause and effect~\citep{holliday2024conditional}, or engage in circular arguments~\citep{mouchel2025logical} while still producing seemingly plausible answers.
These limitations restrict their applicability in settings that require high levels of accuracy and reliability.

Formal methods~(FMs), powered by symbolic solvers, enable rigorous reasoning and provide a promising way to mitigate these limitations~\citep{weyhrauch1980prolegomena, woodcock2009formal, pan2023logiclm, xu2024faithful}.
Therefore, neuro-symbolic systems that integrate LLMs with FMs have attracted increasing research attention~\citep{chandre2025neuro, yang2025neuro, belle2026future}.
In a typical neuro-symbolic workflow, a neural model (e.g., an LLM) automatically translates the problem expressed in NL into formal representations, a process known as \emph{autoformalization}, after which a symbolic solver reasons over these representations.
Although this workflow makes the reasoning process machine-verifiable and the resulting conclusion mathematically provable, its correctness guarantees apply only to the translated formal representations, not to the original NL problem~\citep{kneuper1997limits, pan2023logiclm, olausson2023linc}.
Consequently, the main challenge shifts from validating LLM-generated reasoning to ensuring semantic consistency during the autoformalization process~\citep{olausson2023linc, ryu2025divide, chen2026reform}.

\begin{figure}[!t]
    \centering
    \includegraphics[width=1.00\linewidth, trim=0cm 0.25cm 0cm 0cm, clip]{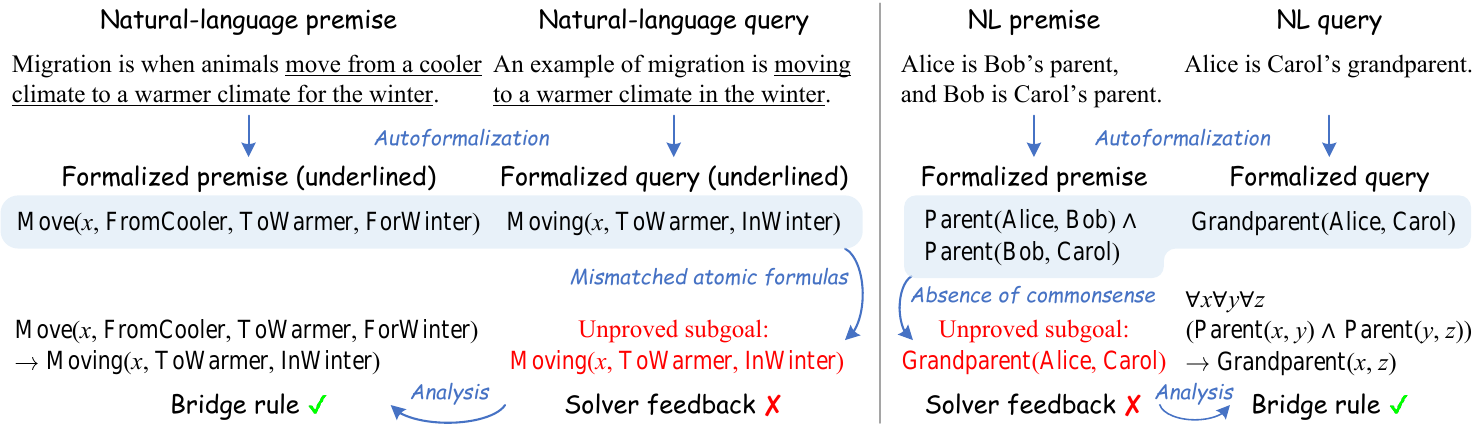}
    \caption{Examples of major challenges in faithful autoformalization and our proposed strategy.}
    \label{fig:intro}
\end{figure}

Specifically, an autoformalized result may be syntactically correct and semantically plausible, yet still fail to retain the semantic relations required for proof composition, leading to failures in downstream symbolic reasoning.
A major source of such failures is \emph{variation in linguistic form} and \emph{implicit semantic content in NL}~\citep{gerber2012semantic, bhagat2013paraphrase, moore2026evaluating}.
Consider the left-hand example in Figure~\ref{fig:intro}.
The NL premise uses the verb “move,” whereas the NL query uses its gerund form “moving;” similarly, the NL premise uses the phrase “for the winter,” whereas the NL query uses “in the winter.”
Although these expressions convey equivalent meanings in this context, their different linguistic forms lead to distinct predicate symbols, “$\mathsf{Move}$” and “$\mathsf{Moving}$,” as well as distinct constants, “$\mathsf{ForWinter}$” and “$\mathsf{InWinter}$,” in the formalized results.
Moreover, the phrase “to a warmer climate” implies that the movement originates in a cooler climate.
This information is explicitly stated in the NL premise but implicit in the NL query, leading to the additional argument term “$\mathsf{FromCooler}$” in the formalized premise.
Consequently, even faithful autoformalization may yield mismatched atomic formulas for the premise and the query: $\mathsf{Move}(x, \mathsf{FromCooler}, \mathsf{ToWarmer}, \mathsf{ForWinter})$ and $\mathsf{Moving}(x, \mathsf{ToWarmer}, \mathsf{InWinter})$.
Symbolic solvers therefore treat them as distinct formulas, even though they encode equivalent meanings in the given context.
Another important source of failures is the absence of commonsense knowledge about the physical and social world~\citep{davis2017logical, toroghi2024verifiable, teo2026survey}.
Consider the right-hand example in Figure~\ref{fig:intro}.
Although humans readily recognize the basic commonsense fact that “a parent's parent is a grandparent,” symbolic solvers treat “$\mathsf{Parent}$” and “$\mathsf{Grandparent}$” as unrelated predicate symbols unless this relationship is explicitly encoded as a symbolic rule or axiom.
Consequently, solvers are unable to complete the intended symbolic reasoning.

To overcome these challenges, we propose \emph{Proof-Obligation-Guided Bridging}~(POGB), a method for recovering missing semantic relations in the formal representations generated by autoformalization, without requiring LLMs to perform potentially unreliable multi-step reasoning.
Specifically, we construct a grounding table that records each formal element with its corresponding NL semantic grounding and makes this information accessible throughout the reasoning process.
We then conduct a \emph{proof-obligation-guided search} to identify the missing semantic relations required for the proof to proceed.
The resulting candidate semantic bridges are evaluated by the LLM based on the recorded NL semantic groundings.
In this way, LLM involvement is restricted to initial autoformalization and the subsequent evaluation of candidate semantic bridges, while symbolic solvers perform the reasoning (including quantifier instantiation, logical decomposition, recursive discharge, and proof construction) and final verification.
For the examples shown in Figure~\ref{fig:intro}, the proposed method therefore establishes the following semantic bridges: $\mathsf{Move}(x, \mathsf{FromCooler}, \mathsf{ToWarmer}, \mathsf{ForWinter}) \to \mathsf{Moving}(x, \mathsf{ToWarmer}, \mathsf{InWinter})$ and $\forall x \forall y \forall z.\,(\mathsf{Parent}(x, y) \land \mathsf{Parent}(y, z)) \to \mathsf{Grandparent}(x, z)$.

Overall, the key innovations and main contributions of our research can be summarized as follows:
\begin{itemize}[leftmargin=2em, labelsep=0.5em]
    \item We introduce a grounding table that records the NL semantic grounding for each formal element during autoformalization. This table provides coarse-grained type information to constrain which instantiations are admissible and fine-grained NL information to guide the recovery of semantic relations missing from the formal representations when exact symbolic matching fails.
    \item We propose proof-obligation-guided bridging to identify semantic bridges when the symbolic solver encounters an unresolved proof obligation. The method decouples semantic understanding from logical reasoning by assigning the former to the neural model and the latter to the symbolic solver. Furthermore, we prove the method's soundness through theoretical analysis.
    \item Extensive experiments across diverse logical reasoning benchmarks demonstrate that our proposed method significantly improves end-to-end reasoning accuracy while substantially enhancing the logical validity and machine verifiability of the reasoning process.
\end{itemize}

\section{Related Work}
\label{sec:related_work}

Neuro-symbolic approaches aim to combine the flexible language understanding of neural models with the rigorous reasoning of symbolic solvers, leveraging the complementary strengths of both paradigms~\citep{li2026survey}.
To improve the reasoning capabilities of LLMs, a series of studies integrates symbolic expressions and logical rules into chain-of-thought~(CoT) prompting~\citep{xu2024faithful} and, more broadly, throughout the LLM reasoning process~\citep{toroghi2024verifiable, xu2025aristotle}.
Recent studies also leverage feedback from formal verification to guide model training~\citep{xu2026logicreward, cao2026pushing}.
Complementary to these LLM-centric reasoning methods, solver-centric reasoning methods~\citep{lyu2023faithful, pan2023logiclm, olausson2023linc} typically adopt a \emph{translate-then-solve} architecture: an LLM first translates the problem expressed in NL into formal representations, and then a symbolic solver reasons over these representations.
This architecture makes the reasoning process logically valid and machine-verifiable, which is particularly valuable for complex problems.
However, it shifts much of the burden to the translation fidelity.
Consequently, overall performance depends largely on the quality of the generated formal representations.

Automatic translation of NL into formal representations is commonly referred to as \emph{autoformalization}.
Research in this area has traditionally focused on formal mathematics~\citep{wang2018first, szegedy2020promising, wu2022autoformalization} and has recently expanded to a broader range of tasks~\citep{mensfelt2026towards}.
Among these tasks, logical reasoning tasks are particularly challenging to autoformalize because they involve a wide variety of linguistic expressions and often require contextual understanding and real-world knowledge~\citep{pan2023logiclm, lalwani2025autoformalizing}.
Consequently, their resulting formal representations are particularly likely to contain lexical, syntactic, and semantic errors.
Existing research has addressed these issues by incorporating feedback from solver error messages~\citep{pan2023logiclm}, guiding generation with abstract syntax trees~(ASTs)~\citep{putra2026nl2logic}, and performing semantic verification~\citep{ryu2025divide, raza2025instantiation}.
Although these methods substantially improve executability, syntactic validity, and semantic faithfulness, they may still fail to ensure the global semantic consistency of the generated formal representations.

Specifically, two NL statements may each be translated into a locally plausible formal representation, while their semantically related expressions may still be mapped to symbolically unrelated predicates, as shown in Figure~\ref{fig:intro}.
Because the symbolic solver cannot access the NL semantics underlying these predicates, relevant context, or commonsense knowledge, it cannot infer the intended semantic relations from the formal representations alone and encode them explicitly as additional symbolic rules or axioms.
As a result, proof search cannot link these predicates and fails when the target derivation requires interactions between them, even if every statement has been faithfully formalized in isolation.
Recent advances attempt to mitigate this problem through two types of methods.
Premise-enhanced methods~\citep{hu2025ltrag, callewaert2025verus, li2026llms} use LLM-based reasoning or retrieval augmentation to complete missing semantic relations and align formal representations \emph{before proof search begins}.
However, because these modifications are made without feedback from the proof process, such methods cannot reliably anticipate which missing relations will obstruct a particular derivation in the proof.
By contrast, proof- or verification-guided methods~\citep{lee2025symba, quan2025faithful, quan2026decompose, singh2026verge} use solver feedback \emph{after failed proof attempts}.
However, they typically rely on an LLM to repair these failures, potentially introducing counterfactual assumptions or modifications not warranted by the original premises.
In summary, both pre-proof completion and post-proof repair have inherent limitations; therefore, we propose a real-time bridging approach that operates during proof, \mbox{which we term \textbf{proof-time bridging}.}

\section{Methodology}
\label{sec:method}
\begin{figure}[!t]
    \centering
    \includegraphics[width=0.99\linewidth, trim=0cm 0.2cm 0cm 0.2cm, clip]{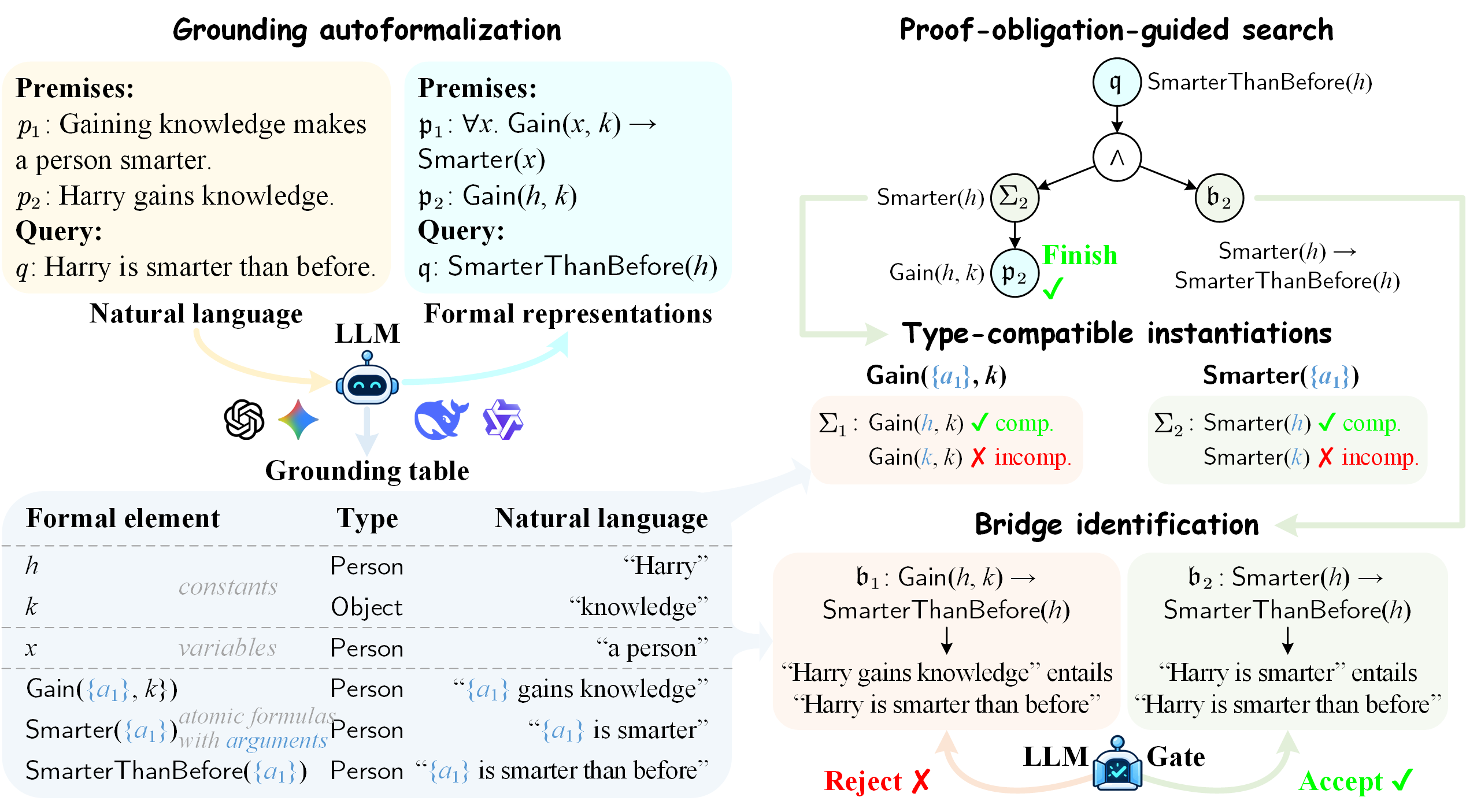}
    \caption{Illustration of the proposed approach.
    Variables in the atomic formulas of the grounding table are replaced with argument placeholders $\{a_i\}$, which are highlighted in blue and subsequently instantiated with type-compatible constants.}
    \label{fig:pipe}
\end{figure}

In this section, we present our proposed approach, Proof-Obligation-Guided Bridging~(POGB), as illustrated in Figure~\ref{fig:pipe}.
We begin with a grounding autoformalization step, in which an LLM translates the problem expressed in NL into formal representations while maintaining a grounding table that records the type and associated NL information for each formal element.
This table then serves as a \emph{proof-time interface} for \emph{proof-obligation-guided search}.
During this search, type information constrains which instantiations are admissible, while NL information guides the identification of semantic bridges via an LLM-based $\operatorname{Gate}$ when symbolic reasoning encounters an unresolved proof obligation.
This design keeps all logical reasoning under the solver's control while restricting the LLM's role to autoformalization and the evaluation of candidate semantic bridges.

\subsection{Problem Formulation}
\label{sec:problem-formulation}

Let $\symbqa = (\symbPre,\symbhyp)$ denote a problem comprising a set of NL premises $\symbPre = \{\symbpre_i\}_{i=1}^n$ and an NL query $\symbhyp$.
We use a grounding autoformalization $\symbAutofm$ to map $\symbqa$ to $\symbAutofm(\symbqa) = (\symbPF,\symbHF,\symbSymTab)$, thereby yielding formal representations that are explicitly associated with their NL semantics in $\symbqa$.
Here, $\symbPF = \{\symbpf_i\}_{i=1}^n$ is the set of formalized premises, where $\symbpf_i$ denotes the $i$th formalized premise; $\symbHF$ is the formalized query; and $\symbSymTab$ is a grounding table that records the NL semantic grounding of every formal element (see Section~\ref{sec:grounding-interface} for details).
We adopt first-order logic (FOL) as the target formal language.

Consider two proof goals corresponding to the query and its negation: $\symbHF$ and $\neg\symbHF$.
For each goal $\symbgoal\in\{\symbHF,\neg\symbHF\}$, the symbolic solver performs a proof search and identifies unresolved proof obligations resulting from missing semantic relations.
Let $\symbSolver$ denote the symbolic solver.
Our objective is to find a \emph{reasonable} bridge set $\symbBridge$ that enables the proof to be completed:
\begin{equation}
\label{eq:accepted-completion}
\symbSolver(\symbPF\cup\symbBridge, \symbgoal) = \textsc{Proved}
\quad\land\quad
\operatorname{Gate}(\symbBridge, \symbSymTab) = \textsc{Accepted}.
\end{equation}
Here, $\symbBridge=\{\symbbridge_j\}_{j=1}^{m}$, where each $\symbbridge_j$ is a semantic bridge that explicitly encodes an entailment relation supported by the NL semantics but not represented in the symbolic ontology.
The LLM-based $\operatorname{Gate}$ evaluates only whether these candidate semantic bridges are reasonable given the grounding table $\symbSymTab$; it does not perform proof search, conduct intermediate reasoning, or repair failures in response to solver feedback.
The final decision is determined by the proof outcomes for the two goals:
\begin{equation*}
\operatorname{Decide}(\symbqa) =
\begin{cases}
\textsc{Entailed},
    & \bigl(\symbSolver(\symbPF\cup\symbBridge, \symbHF),\ \symbSolver(\symbPF\cup\symbBridge, \neg\symbHF)\bigr)
    = \bigl(\textsc{Proved},\ \textsc{Failed}\bigr),\\
\textsc{Contradicted},
    & \bigl(\symbSolver(\symbPF\cup\symbBridge, \symbHF),\ \symbSolver(\symbPF\cup\symbBridge, \neg\symbHF)\bigr)
    = \bigl(\textsc{Failed},\ \textsc{Proved}\bigr),\\
\textsc{Unknown},
    & \bigl(\symbSolver(\symbPF\cup\symbBridge, \symbHF),\ \symbSolver(\symbPF\cup\symbBridge, \neg\symbHF)\bigr)
    = \bigl(\textsc{Failed},\ \textsc{Failed}\bigr),\\
\textsc{Conflicted},
    & \bigl(\symbSolver(\symbPF\cup\symbBridge, \symbHF),\ \symbSolver(\symbPF\cup\symbBridge, \neg\symbHF)\bigr)
    = \bigl(\textsc{Proved},\ \textsc{Proved}\bigr).
\end{cases}
\label{eq:solver-decision}
\end{equation*}

\subsection{The Grounding Table as a Proof-Time Interface}
\label{sec:grounding-interface}

As discussed in Sections~\ref{sec:intro} and \ref{sec:related_work}, even when individual NL statements are faithfully formalized, their semantically related expressions may still be mapped to symbolically unrelated predicates.
To recover the semantic relations between such predicates during proof search, we maintain two complementary kinds of information for every formal element.
Let $\symbterm$ denote a formal element occurring in $\symbPF$ or $\symbHF$, including a constant, a variable, or an atomic formula.
For each $\symbterm$, the grounding table $\symbSymTab$ records both type information, $\operatorname{type}_{\symbSymTab}(\symbterm)$, and NL information, $\operatorname{NL}_{\symbSymTab}(\symbterm)$, thereby \emph{providing an interface for proof-time inference}.

Inspired by type systems~\citep{cardelli1996type}, $\operatorname{type}_{\symbSymTab}(\symbterm)$ retains a coarse-grained semantic category assigned to $\symbterm$ by the LLM.
This category constrains which instantiations are admissible, thereby narrowing the search space for candidate semantic bridges.
For instance, in the running example in Appendix~\ref{app:exam}, a variable of type $\mathsf{Person}$ can be instantiated with $h$ (Harry) but not with $w$ (\emph{Walden}).
By contrast, $\operatorname{NL}_{\symbSymTab}(\symbterm)$ retains the finer-grained NL semantics of $\symbterm$ by storing referring expressions (e.g., “Harry,” “\emph{Walden},” “a person,” and “a book”) and predicate meanings (e.g., “$\{a_1\}$ reads $\{a_2\}$”).
When exact symbolic matching fails, this information guides the search for plausible semantic bridges between \emph{type-compatible} candidates, such as the bridge between $\mathsf{Smarter}(h)$ and $\mathsf{SmarterThanBefore}(h)$.
We next show how this interface supports \emph{proof-obligation-guided search}.

\subsection{Proof-Obligation-Guided Search}
\label{sec:proof-completion}

We propose a proof-search method controlled by a symbolic solver and guided by proof obligations, as described in Algorithms~\ref{alg:direct-search} and \ref{alg:grounding-retrieval}.
Algorithm~\ref{alg:direct-search} recursively decomposes each obligation through symbolic reasoning.
When symbolic reasoning alone is insufficient to discharge an obligation, Algorithm~\ref{alg:direct-search} invokes Algorithm~\ref{alg:grounding-retrieval} to identify local semantic bridges.
Algorithm~\ref{alg:grounding-retrieval} then returns the identified bridges together with the residual obligations required to establish each bridge, after which Algorithm~\ref{alg:direct-search} recursively discharges these residual obligations.
A running example and a range of case studies are presented in Appendices~\ref{app:exam} and \ref{app:case-studies}, respectively.

\begin{algorithm}[!t]
\caption{Proof-obligation-guided search}
\label{alg:direct-search}
\begin{algorithmic}[1]\small
\Require A set of formalized premises~$\symbPF$, a symbolic solver~$\symbSolver$, a proof obligation~$\phi$, a set of ancestor obligations~$\symbAncestor$, and a grounding table~$\symbSymTab$.
\Ensure A set of accepted bridges sufficient to prove $\phi$ from $\symbPF$, or \textsc{Failed} if the search fails.
\Function{Prove}{$\phi, \symbAncestor, \symbSymTab$}
    \If{$\symbSolver(\symbPF, \phi) = \textsc{Proved}$}
    \Comment{Discharge $\phi$ directly with the symbolic solver}
        \State \Return $\varnothing$
    \EndIf
    \State $\phi \gets \Call{Normalize}{\phi}$
    \Comment{Rewrite $\phi$ in canonical form}
    \If{$\Call{Cyclic}{\phi, \symbAncestor}$}
    \Comment{Reject circular reasoning}
        \State \Return \textsc{Failed}
    \EndIf
    \State $\symbAncestor^\prime \gets \symbAncestor \cup \{\phi\}$
    \Comment{Record the current proof obligation to check the circular reasoning}
    \If{$\phi = \exists x.\,\psi$}
    \Comment{Branch over type-compatible instantiations of $x$}
        \State \Return any successful result of $\Call{Prove}{\psi^\prime, \symbAncestor^\prime, \symbSymTab}$ with $\psi^\prime \in \Call{Inst}{\psi,\symbSymTab}$
    \ElsIf{$\phi = \forall x.\,\psi$}
    \Comment{Introduce a fresh constant $\alpha$ and prove $\psi$ after mapping variable $x$ to $\alpha$}
        \State \Return $\Call{Prove}{\psi[x \mapsto \alpha], \symbAncestor^\prime, \symbSymTab \cup \{ (\alpha, \operatorname{type}_{\symbSymTab}(x), \operatorname{NL}_{\symbSymTab}(x)) \}}$
    \ElsIf{$\phi = \phi_1 \land \phi_2$}
    \Comment{Discharge both sub-obligations}
        \State \Return $\Call{Prove}{\phi_1, \symbAncestor^\prime, \symbSymTab} \cup \Call{Prove}{\phi_2, \symbAncestor^\prime, \symbSymTab}$
    \ElsIf{$\phi = \phi_1 \lor \phi_2$}
    \Comment{Discharge at least one sub-obligation}
       \State \Return the successful result of $\Call{Prove}{\phi_1, \symbAncestor^\prime, \symbSymTab}$ or $\Call{Prove}{\phi_2, \symbAncestor^\prime, \symbSymTab}$
    \EndIf
    \For{each $(\symbBridge, \symbobligation)$ yielded by $\Call{Identify}{\phi, \symbPF, \symbSymTab}$}
    \Comment{$\Call{Identify}{\phi, \symbPF, \symbSymTab}$ is given in Algorithm~\ref{alg:grounding-retrieval}}
        \State $\symbBridge_{\symbobligation} \gets \Call{Prove}{\symbobligation, \symbAncestor^\prime, \symbSymTab}$
        \If{$\symbBridge_{\symbobligation} \neq \textsc{Failed}$}
        \Comment{The residual proof obligation has been discharged}
            \State \Return $\symbBridge \cup \symbBridge_{\symbobligation}$
            \Comment{Combine the accepted bridges}
        \EndIf
    \EndFor
    \State \Return \textsc{Failed}
    \Comment{The search fails}
\EndFunction
\end{algorithmic}
\end{algorithm}

\subsubsection{Solver-Controlled Recursion}

Algorithm~\ref{alg:direct-search} defines a recursive function, $\Call{Prove}{\phi, \symbAncestor, \symbSymTab}$, that performs proof-obligation-guided search.
Here, $\phi$ denotes the current proof obligation and is initially set to $\symbgoal$; $\symbAncestor$ denotes the set of ancestor obligations to detect circular reasoning and is initially empty; and $\symbSymTab$ is the grounding table.
The solver first attempts to discharge $\phi$ directly through symbolic reasoning.
If this attempt fails, it normalizes $\phi$ and distinguishes cases based on the top-level logical structure of $\phi$.

For an existential obligation $\phi = \exists x.\,\psi$, the solver branches over the type-compatible instantiations of $x$ generated by the operator $\Call{Inst}{\psi, \symbSymTab}$, where $x$ may denote a set of variables.
More precisely, for a formula $\psi$ containing variables $x_1,\ldots,x_n$,
\begin{equation*} 
    \Call{Inst}{\psi, \symbSymTab} = \left\{ \psi[\theta] \;\middle|\; \theta = \{x_i \mapsto c_i\}_{i=1}^{n} \text{ and } \operatorname{type}_{\symbSymTab}(c_i) \preceq \operatorname{type}_{\symbSymTab}(x_i) \text{ for all } i \right\}.
\end{equation*}
Here, $\theta$ is a substitution that maps each variable $x_i$ to a constant $c_i$; $\psi[\theta]$ denotes the result of applying $\theta$ to $\psi$; and $\tau_1\preceq\tau_2$ denotes that $\tau_1$ is a subtype of $\tau_2$, such as $\mathsf{Student}\preceq\mathsf{Person}$.
Type information thus rules out type-incompatible instantiations before bridge identification begins.
For a universal obligation $\phi = \forall x.\,\psi$, the solver introduces a fresh constant $\alpha$ representing an arbitrary value of $x$ and then proves $\psi[x\mapsto\alpha]$, following the standard eigenvariable technique~\citep{lincoln1994proof}.
For a conjunctive obligation $\phi = \phi_1 \land \phi_2$, both sub-obligations must be discharged.
In contrast, for a disjunctive obligation $\phi = \phi_1 \lor \phi_2$, it suffices to discharge \mbox{at least one sub-obligation.}

\begin{algorithm}[!t]
\caption{Semantic bridge identification}
\label{alg:grounding-retrieval}
\begin{algorithmic}[1]\small
\Require An unresolved obligation $\phi$, a set of formalized premises $\symbPF$, a grounding table $\symbSymTab$, and a threshold $t$.
\Ensure A set of accepted semantic bridge (possibly \textsc{Failed}) and its corresponding residual obligation.
\Function{Identify}{$\phi, \symbPF, \symbSymTab$}
    \State $\mathcal{Q} \gets \varnothing$
    \Comment{Initialize the candidate pool}
    \ForAll{$\symbInst \subseteq \bigcup_{\symbpf \in \symbPF} \Call{Inst}{\symbpf, \symbSymTab}$}
    \Comment{Enumerate subsets of all type-compatible instantiations}
        \ForAll{$S \subseteq \bigcup_{\symbinst \in \symbInst} \Call{Lit}{\symbinst}$ with $|S| \leq 2$}
        \Comment{Enumerate support sets comprising at most two literals}
            \State $\Sigma \gets \bigwedge_{s \in S} s$
            \Comment{Construct the candidate semantic support}
            \State $\symbobligation \gets \Call{Abduce}{\symbInst, \Sigma}$
            \Comment{Derive the residual proof obligation}
            \State $\rho \gets \operatorname{sim} (\operatorname{NL}_{\symbSymTab}(\Sigma), \operatorname{NL}_{\symbSymTab}(\phi))$
            \Comment{Compute semantic similarity}
            \State $\mathcal{Q} \gets \mathcal{Q} \cup \{(\Sigma, \symbobligation, \rho)\}$
        \EndFor
    \EndFor
    \For{$(\Sigma, \symbobligation, \rho) \in \mathcal{Q}$ in nonincreasing order of $\rho$}
    \Comment{Evaluate candidates in ranked order}
        \State $\symbBridge \gets \varnothing$ if $\Sigma = \phi$; otherwise $\symbBridge \gets \{\Sigma \rightarrow \phi\}$
        \If{$\symbBridge = \varnothing$ \textbf{or} $\Call{NLI}{\operatorname{NL}_{\symbSymTab}(\Sigma), \operatorname{NL}_{\symbSymTab}(\phi)} \geq t$}
        \Comment{Perform NLI filtering}
            \If{$\operatorname{Gate}(\symbBridge,\symbSymTab) = \textsc{Accepted}$}
            \Comment{Evaluate the bridge using the LLM-based $\operatorname{Gate}$}
                \State \textbf{yield} $(\symbBridge, \symbobligation)$
            \EndIf
        \EndIf
    \EndFor
\EndFunction
\end{algorithmic}
\end{algorithm}

\subsubsection{Semantic Bridge Identification}

If $\phi$ remains unresolved after the above process, Algorithm~\ref {alg:grounding-retrieval} is invoked to identify bridges that can provide semantic support for $\phi$.
The key idea is to address two questions separately: \emph{which semantic support can bridge the gap to the current proof obligation}, and \emph{what residual obligation must still be discharged to establish that support}.
The former is addressed by LLM-based evaluation, whereas the latter is addressed by symbolic reasoning.

Specifically, for each formalized premise $\symbpf \in \symbPF$, the operator $\Call{Inst}{\symbpf, \symbSymTab}$ first generates type-compatible instantiations.
For each instantiation $\symbinst$, let $\Call{Lit}{\symbinst}$ denote the set of literals it contains, where a literal is an atomic formula or its negation.
For example, the instantiation $\mathsf{Gain}(h,k) \rightarrow \mathsf{Smarter}(h)$ is equivalent to $\neg\mathsf{Gain}(h,k) \lor \mathsf{Smarter}(h)$, which contains the literals $\neg\mathsf{Gain}(h,k)$ and $\mathsf{Smarter}(h)$.
Algorithm~\ref{alg:grounding-retrieval} then considers a subset $\symbInst$ of all type-compatible instantiations and selects a support set $S \subseteq \bigcup_{\symbinst \in \symbInst} \Call{Lit}{\symbinst}$, whose literals may come from multiple premises and may jointly support the current obligation $\phi$.
For computational tractability, $S$ is restricted to at most two literals.
The literals in $S$ are conjoined to form a candidate \emph{semantic support} $\Sigma = \bigwedge_{s \in S} s$, yielding a candidate \emph{semantic bridge} $\Sigma \rightarrow \phi$.
For example, when $\phi = \mathsf{SmarterThanBefore}(h)$, selecting $S = \{\mathsf{Smarter}(h)\}$ yields $\Sigma = \mathsf{Smarter}(h)$ and the corresponding bridge $\mathsf{Smarter}(h) \rightarrow \mathsf{SmarterThanBefore}(h)$.
Next, candidate semantic bridges are filtered using a lightweight semantic similarity model and a natural language inference~(NLI) model, both of which take $\operatorname{NL}_{\symbSymTab}(\Sigma)$ and $\operatorname{NL}_{\symbSymTab}(\phi)$ as inputs.
Finally, the LLM-based $\operatorname{Gate}$ evaluates whether each remaining bridge holds.

Even after a bridge is accepted by $\operatorname{Gate}$, its support $\Sigma$ may remain unresolved.
We therefore use logical abduction~\citep{josephson1996abductive} to derive a residual proof obligation $\symbobligation$ that, together with the instantiations in $\symbInst$, is sufficient to establish $\Sigma$:
\begin{equation*}
\symbobligation = \Call{Abduce}{\symbInst,\Sigma},
\qquad
\left(\bigwedge\nolimits_{\symbinst \in \symbInst}\symbinst\right) \land \symbobligation \models \Sigma.
\end{equation*}
The residual obligation $\symbobligation$ is then passed to Algorithm~\ref{alg:direct-search} for recursive discharge.
Thus, Algorithm~\ref{alg:grounding-retrieval} decouples semantic understanding from logical reasoning:
neural models evaluate only the candidate semantic bridge $\Sigma \rightarrow \phi$, whereas the residual obligation required to establish $\Sigma$ is derived symbolically through logical abduction and must still be discharged by the symbolic solver.

\subsubsection{Termination and Soundness}

When the search succeeds, Algorithm~\ref{alg:direct-search} returns a bridge set that satisfies both criteria in \Eqref{eq:accepted-completion}:
the set enables the solver to complete the proof of goal $\symbgoal$, and every bridge in the set is accepted by $\operatorname{Gate}$.
Theoretical proof of this soundness guarantee is provided in Appendix~\ref{app:recursive-soundness}.
A search branch fails if the current obligation already appears on its ancestor path, if all candidate bridges are rejected, or if a search limit is reached.
The ancestor check aims to prevent circular reasoning~\citep{bol1991analysis}: if an attempt to prove $\phi$ generates $\psi$ and a subsequent attempt to prove $\psi$ regenerates $\phi$, the repeated obligation is rejected because it cannot serve as its own justification.

\section{Experiments}
\label{sec:experiment}
\subsection{Experimental Setup}
\label{sec:exp-setup}

\textbf{Datasets.}
We evaluate the proposed method, POGB, on five logical reasoning benchmarks:
FOLIO~\citep{han2024folio}, ProofWriter~\citep{tafjord2021proofwriter}, PrOntoQA~\citep{saparov2023language}, ProverQA~\citep{qi2025large}, and EntailmentBank~\citep{dalvi2021explaining}. 
For ProverQA, we use only the \emph{hard} subset.
These benchmarks cover both template-constrained synthetic language and linguistically diverse, human-written NL.
They also vary in their reliance on implicit commonsense knowledge and in proof complexity.
Additional dataset details are provided in Appendix~\ref{app:datasets}.
We report end-to-end reasoning accuracy on the first four benchmarks in Table~\ref{tab:main-results} and the verified proof rate on all benchmarks in Table~\ref{tab:formal-reliability}, with corresponding analyses in Sections~\ref{sec:exp-main} and \ref{sec:exp-formal}, respectively.

\textbf{Models and baselines.}
We conduct experiments using four LLMs: Gemini3-Flash~\citep{googledeepmind2025gemini3flash}, DeepSeek-V3.2~\citep{liu2025deepseek}, Qwen3.6-Flash~\citep{qwen36_35b_a3b}, and GPT-5.5~\citep{openai2026gpt55}.
For each LLM, we compare POGB with two standard prompting methods---Direct Prediction~(Direct) and Chain-of-Thought~(CoT)~\citep{wei2022chain}---and three representative neuro-symbolic methods: Logical Inference via Neurosymbolic Computation~(LINC)~\citep{olausson2023linc}, Logic-LM~\citep{pan2023logiclm}, and Symbolic CoT~(SymbCoT)~\citep{xu2024faithful}.

\textbf{Settings.} 
For each baseline, we follow its standard prompting and inference protocols, including repeated sampling, iterative refinement, and fallback mechanisms.
Specifically, LINC samples three formalizations and aggregates the corresponding solver outputs by voting; Logic-LM performs up to three rounds of self-refinement and uses a CoT fallback mechanism; and SymbCoT executes the complete translator--planner--solver--verifier pipeline.
For POGB, we sample up to three formalizations, terminating early once a valid formal proof is found and falling back to CoT otherwise.
For semantic bridge identification, we use \texttt{all-MiniLM-L6-v2}~\citep{reimers2019sentence} to compute semantic similarity and \texttt{roberta-large-mnli}~\citep{liu2019roberta} for NLI.
The NLI entailment threshold $t$ is set to 0.80 across all datasets except EntailmentBank, \mbox{for which we use 0.75.}

\begin{table}[!t]\small
    \renewcommand{\arraystretch}{1.1}
    \centering
    \caption{End-to-end reasoning accuracy (\%). The evaluation set size ($N$) for each dataset is shown below its column header.}
    \label{tab:main-results}
    \setlength{\tabcolsep}{4.0pt}
    \begin{tabular}{llccccc}
    \toprule
    \textbf{LLM} & \textbf{Method}
    & \makecell{\textbf{FOLIO}\\\textcolor{gray}{$N = 204$}}
    & \makecell{\textbf{ProofWriter}\\\textcolor{gray}{$N = 600$}}
    & \makecell{\textbf{PrOntoQA}\\\textcolor{gray}{$N = 500$}}
    & \makecell{\textbf{ProverQA}\\\textcolor{gray}{$N = 500$}}
    & \textbf{Average} \\
    \midrule
    \multirow{6}{*}{\textbf{Gemini3-Flash}}
    & Direct    & 69.61 & 77.50 & 95.80 & 65.00 & 78.22 \\
    & CoT       & 83.82 & 95.33 & \textbf{100.00} & 74.80 & 89.63 \\
    & LINC      & 73.04 & 98.33 & \textbf{100.00} & 64.60 & 86.59 \\
    & Logic-LM  & 82.35 & 99.67 & 99.60 & 73.00 & 90.30 \\
    & SymbCoT   & 79.90 & 93.83 & \textbf{100.00} & 77.40 & 89.41 \\
    \rowcolor{tabshadow}\cellcolor{white}
    & POGB (Ours) & \textbf{88.73} & \textbf{100.00} & \textbf{100.00} & \textbf{89.00} & \textbf{95.68} \\
    \midrule
    \multirow{6}{*}{\textbf{DeepSeek-V3.2}}
    & Direct    & 65.69 & 57.67 & 68.20 & 58.80 & 61.81 \\
    & CoT       & 84.80 & 91.67 & \textbf{100.00} & 69.40 & 87.03 \\
    & LINC      & 69.12 & 98.50 & \textbf{100.00} & 67.00 & 86.86 \\
    & Logic-LM  & 78.43 & 93.00 & 93.20 & 66.80 & 84.15 \\
    & SymbCoT   & 75.49 & 90.83 & 98.40 & 81.80 & 88.69 \\
    \rowcolor{tabshadow}\cellcolor{white}
    & POGB (Ours) & \textbf{90.69} & \textbf{99.83} & \textbf{100.00} & \textbf{84.40} & \textbf{94.57} \\
    \midrule
    \multirow{6}{*}{\textbf{Qwen3.6-Flash}}
    & Direct    & 85.29 & 93.33 & \textbf{100.00} & 76.80 & 89.69 \\
    & CoT       & 82.84 & 94.33 & \textbf{100.00} & 74.60 & 89.14 \\
    & LINC      & 73.04 & 98.33 & 99.40 & 64.40 & 86.36 \\
    & Logic-LM  & 84.80 & 96.17 & 95.80 & 74.00 & 88.64 \\
    & SymbCoT   & 81.37 & 93.00 & 89.00 & 80.00 & 86.97 \\
    \rowcolor{tabshadow}\cellcolor{white}
    & POGB (Ours) & \textbf{87.75}  & \textbf{99.17} & \textbf{100.00} & \textbf{83.00} & \textbf{93.63} \\
    \midrule
    \multirow{6}{*}{\textbf{GPT-5.5}}
    & Direct    & 77.45 & 98.67 & \textbf{100.00} & 67.80 & 88.08 \\
    & CoT       & 79.41 & 98.50 & \textbf{100.00} & 66.40 & 87.86 \\
    & LINC      & 77.45 & 98.50 & \textbf{100.00} & 70.40 & 88.75 \\
    & Logic-LM  & 85.78 & \textbf{100.00} & \textbf{100.00} & 70.20 & 90.13 \\
    & SymbCoT   & 81.86 & 94.67 & \textbf{100.00} & 71.60 & 88.30 \\
    \rowcolor{tabshadow}\cellcolor{white}
    & POGB (Ours) & \textbf{88.24} & \textbf{100.00} & \textbf{100.00} & \textbf{90.00} & \textbf{95.90}  \\
    \bottomrule
    \end{tabular}
\end{table}

\subsection{Main Results}
\label{sec:exp-main}

As shown in Table~\ref{tab:main-results}, POGB achieves average accuracies of 95.68\%, 94.57\%, 93.63\%, and 95.90\% using Gemini3-Flash, DeepSeek-V3.2, Qwen3.6-Flash, and GPT-5.5 as the underlying LLMs, respectively.
These results correspond to improvements of 5.38, 5.88, 3.94, and 5.77 percentage points over the strongest baseline for each LLM.
Moreover, POGB attains the highest accuracy across \emph{all 16 LLM–dataset combinations}, demonstrating its effectiveness across diverse models and datasets.

The performance gains are particularly significant on benchmarks characterized by great linguistic diversity or complex proof composition.
On FOLIO, which comprises linguistically diverse, human-written instances, POGB outperforms the strongest baseline using the same LLM by up to 5.89 percentage points.
On ProverQA, which requires deeper and more structurally complex deductive reasoning, the corresponding improvement reaches up to 18.40 percentage points.
On template-constrained synthetic benchmarks such as ProofWriter and PrOntoQA, where competitive baselines already approach the accuracy ceiling, POGB achieves near-perfect or perfect accuracy.
Appendix~\ref{app:failure-analysis} provides a detailed failure analysis covering a diverse range of representative error modes.

\subsection{Evaluation of Machine-Verifiable Formal Reasoning}
\label{sec:exp-formal}

A correct final prediction does not necessarily imply a valid reasoning process, even for methods that achieve high end-to-end reasoning accuracy~\citep{chen2025reasoning, arcuschin2026chain}.
Therefore, we further evaluate whether each method can generate a machine-verifiable formal proof that supports the ground-truth label.

Specifically, we re-evaluate the methods on non-\textsc{Unknown} instances from the four benchmarks in Table~\ref{tab:main-results} and include EntailmentBank~\citep{dalvi2021explaining} as an additional stress test.
EntailmentBank is particularly challenging because many semantic relations required to construct its entailment trees are implicit.
Moreover, all of its queries are entailed and thus labeled \textsc{True}, so answer accuracy alone cannot guarantee the validity of the underlying reasoning.
We compare LINC, Logic-LM, and POGB with all CoT fallbacks disabled.
Direct, CoT, and SymbCoT are excluded because their LLM-generated reasoning traces cannot be formally verified.
Our evaluation metric is the verified proof rate~(VPR), defined as the percentage of instances for which the generated formal proof both passes machine verification and supports the ground-truth label.

\begin{table}[!t]\small
    \renewcommand{\arraystretch}{1.1}
    \centering
    \caption{VPR (\%) with Gemini3-Flash as the underlying LLM. The evaluation set size ($N$) for each dataset is shown below its column header.}
    \label{tab:formal-reliability}
    \setlength{\tabcolsep}{2.0pt}
    \begin{tabular}{llcccccc}
    \toprule
    \textbf{LLM} & \textbf{Method}
    & \makecell{\textbf{FOLIO}\\\textcolor{gray}{$N = 136$}}
    & \makecell{\textbf{ProofWriter}\\\textcolor{gray}{$N = 400$}}
    & \makecell{\textbf{PrOntoQA}\\\textcolor{gray}{$N = 500$}}
    & \makecell{\textbf{ProverQA}\\\textcolor{gray}{$N = 326$}}
    & \makecell{\textbf{EntailmentBank}\\\textcolor{gray}{$N = 340$}}
    & \textbf{Average} \\
    \midrule
    \multirow{3}{*}{\textbf{Gemini3-Flash}}
    & LINC      & 63.24 & \textbf{100.00} & \textbf{100.00} & 51.53 & 39.41 & 75.68 \\
    & Logic-LM  & 62.50 & 99.50 & 99.60 & 57.06 & 30.59 & 74.68 \\
    \rowcolor{tabshadow}\cellcolor{white}
    & POGB (Ours) & \textbf{76.47} & \textbf{100.00} & \textbf{100.00} & \textbf{75.15} & \textbf{57.65} & \textbf{84.90} \\
    \bottomrule
    \end{tabular}
\end{table}

As shown in Table~\ref{tab:formal-reliability}, POGB achieves an average VPR of 84.90\% using Gemini3-Flash as the underlying LLM, exceeding the strongest baseline by 9.22 percentage points.
The performance gains are particularly significant on FOLIO, ProverQA, and EntailmentBank, where POGB outperforms the strongest baseline by 13.23, 18.09, and 18.24 percentage points, respectively.
In addition, POGB achieves a perfect VPR of 100\% on both ProofWriter and PrOntoQA.
These results further demonstrate that POGB substantially enhances the logical validity and machine verifiability of the reasoning process across diverse benchmarks.
Results for the remaining LLMs are reported in Appendix~\ref{app:extended-results}.

\begin{table}[!t]\small
    \renewcommand{\arraystretch}{1.09}
    \centering
    \caption{Ablation results (accuracy, \%) for POGB with Gemini3-Flash as the underlying LLM.}
    \label{tab:ablation}
    \begin{tabular}{lcc}
    \toprule
    \textbf{Method variant} & \textbf{FOLIO} & \textbf{ProverQA} \\
    \midrule
    FOL (w/o GRD, BDG, or CoT-FB)              & 69.61 & 71.80 \\
    GRD + LLM-CMP (BDG replaced; w/o CoT-FB)  & 70.59 & 71.40 \\
    FOL + BDG (w/o GRD or CoT-FB)              & 73.53 & 72.40 \\
    GRD + BDG (w/o CoT-FB)      & \textbf{81.86} & \textbf{82.60} \\
    \midrule
    CoT                                         & 83.82 & 74.80 \\
    \rowcolor{tabshadow}
    POGB (Ours; GRD + BDG + CoT-FB)                 & \textbf{88.73} & \textbf{89.00} \\
    \bottomrule
    \end{tabular}
\end{table}

\subsection{Ablation Studies}
\label{sec:exp-ablation}

POGB contains three main components: the grounding table~(GRD), the semantic bridge~(BDG), and the CoT fallback~(CoT-FB).
To assess the contribution of each component, we conduct ablation studies with Gemini3-Flash on FOLIO and ProverQA, which emphasize semantic alignment and complex deductive reasoning, respectively.
We exclude ProofWriter and PrOntoQA from this analysis because all ablation variants achieve near-perfect accuracy on these benchmarks, making it difficult to distinguish the contribution of each component.
We first examine the contributions of GRD and BDG with CoT-FB disabled, as shown in the first four rows of Table~\ref{tab:ablation}.
The \emph{FOL} variant applies the solver directly to the initial FOL representation.
The \emph{GRD + LLM-CMP} variant introduces GRD but replaces BDG with LLM-based completion of missing semantic relations~(LLM-CMP), followed by $\operatorname{Gate}$ evaluation.
The \emph{FOL + BDG} variant removes GRD and CoT-FB from \emph{POGB}, and \emph{GRD + BDG} removes only CoT-FB.
Finally, we restore CoT-FB to obtain the full \emph{POGB} pipeline and compare it with the standalone \emph{CoT}, as shown in the last two rows of Table~\ref{tab:ablation}.

Applying the semantic bridge directly to \emph{FOL} (i.e., \emph{FOL + BDG}) yields modest accuracy gains of 3.92 and 0.60 percentage points on FOLIO and ProverQA, respectively.
Incorporating the grounding table (i.e., \emph{GRD + BDG}) further improves accuracy to 81.86\% and 82.60\%, outperforming \emph{FOL + BDG} by 8.33 and 10.20 percentage points.
Conversely, removing the grounding table not only substantially reduces accuracy but also increases candidate bridges by a factor of 75.2 and $\operatorname{Gate}$ calls by 124.8\%.
Moreover, replacing the semantic bridge in \emph{GRD + BDG} with LLM-based completion (i.e., \emph{GRD + LLM-CMP}) drops performance by 11.27 and 11.20 percentage points.
These results highlight the complementary roles of both components: the grounding table preserves NL semantics and narrows the search space for candidate bridges, while the semantic bridge uses solver-controlled logical reasoning to recover missing semantic relations more reliably than LLM-based completion.

Incorporating CoT fallback into \emph{GRD + BDG} improves accuracy by 6.87 and 6.40 percentage points on FOLIO and ProverQA, respectively.
The resulting full \emph{POGB} pipeline outperforms \emph{CoT} by 4.91 and 14.20 percentage points.
Further analysis shows that the formal component achieves substantially higher accuracy than \emph{CoT} on instances for which it returns a non-\textsc{Unknown} decision, particularly on ProverQA instances requiring longer reasoning chains.
These findings reveal the complementary roles of the formal component and CoT fallback: the former provides more reliable results when it returns a non-\textsc{Unknown} decision, \mbox{while the latter handles the remaining unresolved cases.}

\section{Conclusion}
In this paper, we propose Proof-Obligation-Guided Bridging~(POGB), a method for recovering missing semantic relations in the formal representations generated by autoformalization.
POGB preserves the NL semantic groundings of formal elements and uses proof obligations to localize missing semantic relations, thereby guiding their recovery.
Moreover, POGB decouples semantic understanding from logical reasoning by assigning the former to the neural model and the latter to the symbolic solver.
Specifically, the neural model's role is restricted to autoformalization and the evaluation of candidate semantic bridges, while the symbolic solver retains control over all logical reasoning.
By letting solvers reason and models understand, POGB leverages their complementary strengths and offers a promising approach to neuro-symbolic integration.
It is worth noting that the effectiveness of POGB depends on the quality of autoformalization and the reliability of $\operatorname{Gate}$.
Future advances in LLM-based autoformalization and $\operatorname{Gate}$ evaluation could therefore further enhance POGB’s capabilities.

\section*{AI Use Statement}

In this work, we used generative AI tools for providing feedback on research methodology or experiments, implementing methods, and assisting with (autoformalization) translation.
We have not used generative AI tools for helping develop theoretical models or conceptual frameworks, formulating mathematical claims, providing critical ingredients for proving mathematical claims, assisting in the writing of proofs, cleaning and reformatting dataset, supporting qualitative and thematic data analysis, or interpreting results;
and generating synthetic data sets, proposing or refining hypotheses are not applicable to this work.
Additionally, we used generative AI tools for editing software code, sourcing/searching for information, editing the research paper to improve readability, and identifying relevant literature.
We have reviewed all AI-assisted work.
AI-assisted literature search and methodological suggestions were critically reviewed by the authors, and AI-assisted code was checked and tested for correctness.
All final methodological decisions, experimental analyses, claims, and conclusions were made and verified by the authors.
We take responsibility for the final content of this work, including text, claims or artifacts produced with the aid of generative AI.

\section*{Reproducibility Statement}

To facilitate reproducibility, we provide detailed descriptions of the POGB framework, implementation details, experimental settings, and ablation studies.
We use publicly available benchmarks, with the corresponding data processing and evaluation procedures described in the paper.
We will publicly release the complete source code and experimental configurations upon acceptance.

\bibliography{iclr2027_conference}
\bibliographystyle{iclr2027_conference}

\clearpage
\appendix
\raggedbottom

\section{Running Example}
\label{app:exam}

In this section, we illustrate our proposed method through a simplified example from the FOLIO dataset~\citep{han2024folio}.
The NL premise set $\symbPre = \{\symbpre_1; \symbpre_2; \symbpre_3\}$ states: “Reading a book gives a person knowledge; gaining knowledge makes that person smarter; and Harry read \emph{Walden}.”
The NL query $\symbhyp$ asks whether the statement “Harry is smarter than before” can be concluded from these premises.
Let the constants $h$, $w$, and $k$ denote Harry, \emph{Walden}, and knowledge, respectively.
We first perform a grounding autoformalization $\symbAutofm$ to map $\symbqa = (\symbPre,\symbhyp)$ to
\begin{equation*}
\begin{aligned}
\symbPF = \{\;
    &\symbpf_1:\ \forall x_1\forall y.\ 
        \bigl(\mathsf{Book}(y)\land\mathsf{Read}(x_1,y)\bigr)
        \rightarrow\mathsf{Gain}(x_1,k),\\
    &\symbpf_2:\ \forall x_2.\ 
        \mathsf{Gain}(x_2,k)\rightarrow\mathsf{Smarter}(x_2),\\
    &\symbpf_3:\ \mathsf{Book}(w)\land\mathsf{Read}(h,w)\;\},
\qquad
\symbHF = \mathsf{SmarterThanBefore}(h),
\end{aligned}
\label{eq:running-example}
\end{equation*}
and the grounding table~$\symbSymTab$ shown in Table~\ref{tab:gt}.
During proof-time inference, the solver can therefore access all entries in $\symbSymTab$.
In particular, type information $\operatorname{type}_{\symbSymTab}(\symbterm)$ constrains which instantiations are admissible, whereas NL information $\operatorname{NL}_{\symbSymTab}(\symbterm)$ guides the search for semantic bridges when exact symbolic matching fails.

\begin{table}[H]\small
    \renewcommand{\arraystretch}{1.25}
    \centering
    \caption{The grounding table $\symbSymTab$ of the running example.}
    \label{tab:gt}
    \begin{tabular}{lll}
    \toprule
    \makecell[l]{\textbf{Formal element}\\$\symbterm$}
    & \makecell[l]{\textbf{Type information}\\$\operatorname{type}_{\symbSymTab}(\symbterm)$}
    & \makecell[l]{\textbf{Natural-language information}\\$\operatorname{NL}_{\symbSymTab}(\symbterm)$} \\
    \midrule
    $h$     & $\mathsf{Person}$ & “Harry”\\
    $w$     & $\mathsf{Book}$   & “\emph{Walden}”\\
    $k$     & $\mathsf{Object}$ & “knowledge”\\
    $x_1$   & $\mathsf{Person}$ & “a person”\\
    $x_2$   & $\mathsf{Person}$ & “a person”\\
    $y$     & $\mathsf{Book}$   & “a book”\\
    $\mathsf{Book}(\{a_1\})$
            & $\mathsf{Book}$
            & “$\{a_1\}$ is a book”\\
    $\mathsf{Read}(\{a_1\},\{a_2\})$
            & $\mathsf{Person}, \mathsf{Book}$
            & “$\{a_1\}$ reads $\{a_2\}$”\\
    $\mathsf{Gain}(\{a_1\},k)$
            & $\mathsf{Person}$
            & “$\{a_1\}$ gains knowledge”\\
    $\mathsf{Smarter}(\{a_1\})$
            & $\mathsf{Person}$ & “$\{a_1\}$ is smarter”\\
    $\mathsf{SmarterThanBefore}(\{a_1\})$
            & $\mathsf{Person}$ & “$\{a_1\}$ is smarter than before”\\
    \bottomrule
    \end{tabular}
\end{table}

After completing the grounding autoformalization process described above, we perform the proof-obligation-guided search.
Initialize the proof obligation as $\phi = \symbHF = \mathsf{SmarterThanBefore}(h)$.
Algorithm~\ref{alg:grounding-retrieval} instantiates $\symbpf_1$ and $\symbpf_2$ using the substitutions $x_1 \mapsto h$, $x_2 \mapsto h$, and $y \mapsto w$, yielding $\symbinst_1$ and $\symbinst_2$.
Type compatibility permits these substitutions while ruling out alternatives such as $x_1 \mapsto w$, $x_1 \mapsto k$, $x_2 \mapsto w$, $x_2 \mapsto k$, $y \mapsto h$, and $y \mapsto k$.
Algorithm~\ref{alg:grounding-retrieval} considers $I=\{\symbinst_2\}$ and obtains
\begin{equation*}
    \Call{Lit}{\symbinst_2} = \{ \neg \mathsf{Gain}(h,k), \mathsf{Smarter}(h) \},
\end{equation*}
It then selects $S = \{\mathsf{Smarter}(h)\} \subseteq \Call{Lit}{\symbinst_2}$, and constructs the candidate semantic support $\Sigma = \mathsf{Smarter}(h)$ and the candidate semantic bridge
\begin{align*}
    \symbbridge
    &= \Sigma \rightarrow \phi \\
    &= \mathsf{Smarter}(h) \rightarrow \mathsf{SmarterThanBefore}(h).
\end{align*}
Logical abduction then derives the residual obligation $\symbobligation = \mathsf{Gain}(h,k)$.
Once the LLM-based $\operatorname{Gate}$ accepts $\symbbridge$ based on its NL interpretation that “Harry is smarter” entails “Harry is smarter than before,” Algorithm~\ref{alg:direct-search} proceeds to discharge the residual obligations:
\begin{align*}
    \mathsf{SmarterThanBefore}(h)
    &\xrightarrow[\symbbridge]{\symbpf_2[x_2 \mapsto h]} \{\mathsf{Gain}(h,k)\} \\
    &\xrightarrow{\symbpf_1[x_1 \mapsto h, y \mapsto w]} \{\mathsf{Book}(w), \mathsf{Read}(h,w)\} \\
    &\xrightarrow{\symbpf_3} \checkmark.
\end{align*}
Here, each arrow represents the residual obligations produced in a single round of derivation, with bridging applied as needed.
Finally, premise $\symbpf_3$ discharges the two remaining obligations.
In this example, only the displayed bridge $\symbbridge$ requires LLM evaluation throughout the derivation.

\section{Case Studies}
\label{app:case-studies}

In each entailment-tree comparison below, $\mathrm{step}_i$ labels an inference step. $\mathit{int}_i$ and $\varphi_i$ denotes source intermediate natural-language conclusions and formalized intermediate representation, respectively. 

\subsection{Instantiated Alignment: From Freezing to a Change of State}
\label{app:case-entailmentbank}

\begin{nlproblem}
\textbf{Dataset:} EntailmentBank
\qquad
\textbf{Gold label:} \textsc{True}

\begin{description}[leftmargin=3.4em,labelwidth=2.6em,itemsep=0.14em,parsep=0pt,topsep=0.25em]
  \item[$\symbpre_1$] \textquotedblleft The water reaches its freezing point.\textquotedblright
  \item[$\symbpre_2$] \textquotedblleft Liquid is a kind of state of matter.\textquotedblright
  \item[$\symbpre_3$] \textquotedblleft Freezing is when a substance reaches its freezing point.\textquotedblright
  \item[$\symbpre_4$] \textquotedblleft Water is a kind of substance.\textquotedblright
  \item[$\symbpre_5$] \textquotedblleft Freezing means a substance changes
    from a liquid into a solid by decreasing heat energy.\textquotedblright
  \item[$\symbpre_6$] \textquotedblleft Solid is a kind of state of matter.\textquotedblright
  \item[$\symbhyp$] \textquotedblleft Water will change its state of matter when it reaches its freezing point.\textquotedblright
\end{description}
\end{nlproblem}

\begin{formalizationbox}
\[
\begin{aligned}
\symbpf_{1}:&\ \mathsf{ReachesFreezingPoint}(\mathit{water}),\\
\symbpf_{2}:&\ \mathsf{StateOfMatter}(\mathit{liquid}),\\
\symbpf_{3}:&\ \forall x\bigl(\mathsf{Substance}(x)\rightarrow{}
(\mathsf{Freezing}(x)\leftrightarrow \mathsf{ReachesFreezingPoint}(x))\bigr),\\
\symbpf_{4}:&\ \mathsf{Substance}(\mathit{water}),\\
\symbpf_{5}:&\ \forall x\bigl(\mathsf{Substance}(x)\rightarrow{}
 \bigl(\mathsf{Freezing}(x)\leftrightarrow{}\\[-0.2em]
& (\mathsf{ChangesFromTo}(x,\mathit{liquid},\mathit{solid})
                \land\mathsf{DecreasingHeatEnergy}(x))\bigr)\bigr),\\
\symbpf_{6}:&\ \mathsf{StateOfMatter}(\mathit{solid}).
\end{aligned}
\]
\[
\symbHF: \mathsf{ReachesFreezingPoint}(\mathit{water})
  \rightarrow\mathsf{ChangesStateOfMatter}(\mathit{water}).
\]
\end{formalizationbox}

\begin{semanticbridgebox}[Accepted alignment bridge]
\textbf{Local support.}
\textquotedblleft Water changes from liquid to solid.\textquotedblright

\textbf{Local target.}
\textquotedblleft Water changes its state of matter.\textquotedblright
\[
\symbbridge_{\mathrm{align}}:\quad
\mathsf{ChangesFromTo}(\mathit{water},\mathit{liquid},\mathit{solid})
\rightarrow
\mathsf{ChangesStateOfMatter}(\mathit{water}).
\]
\textbf{Manual audit.}
This is a directionally valid semantic weakening from a named change between
two states to a change of state. 
\end{semanticbridgebox}

\begin{proofsearchbox}
Under implication introduction, the antecedent becomes a local assumption:
\[
\begin{aligned}
\symbHF
&\xrightarrow[\text{assume }\mathsf{ReachesFreezingPoint}(\mathit{water})]
 {\rightarrow\text{-intro}}
 \{\mathsf{ChangesStateOfMatter}(\mathit{water})\}\\
&\xrightarrow{\symbbridge_{\mathrm{align}}}
 \{\mathsf{ChangesFromTo}(\mathit{water},\mathit{liquid},\mathit{solid})\}\\
&\xrightarrow{\symbpf_{5}}
 \{\mathsf{Substance}(\mathit{water}),\mathsf{Freezing}(\mathit{water})\}\\
&\xrightarrow{\symbpf_{3}}
 \{\mathsf{Substance}(\mathit{water}),
   \mathsf{ReachesFreezingPoint}(\mathit{water})\}\\
&\xrightarrow{\symbpf_{4},\,\mathrm{assumption}}\checkmark .
\end{aligned}
\]
\end{proofsearchbox}

\begin{treecomparisonbox}
\begin{minipage}[t]{0.48\linewidth}\vspace{0pt}\raggedright
\textbf{Benchmark gold tree.}
\begin{description}[leftmargin=4.4em,labelwidth=3.7em,itemsep=0.2em,parsep=0pt,topsep=0.25em]
  \item[$\mathrm{step}_1$] $\{\symbpre_{3},\symbpre_{5}\}\Rightarrow
  \mathit{int}_1$:
  reaching a freezing point changes a substance from liquid to solid.
  \item[$\mathrm{step}_2$] $\{\mathit{int}_1,\symbpre_{1},\symbpre_{4}\}
  \Rightarrow \mathit{int}_2$:
  the preceding statement instantiated for water.
  \item[$\mathrm{step}_3$] $\{\mathit{int}_2,\symbpre_{2},\symbpre_{6}\}
  \Rightarrow \symbhyp$.
\end{description}
\end{minipage}\hfill
\begin{minipage}[t]{0.48\linewidth}\vspace{0pt}\raggedright
\textbf{Our derivation.}
\begin{description}[leftmargin=4.4em,labelwidth=3.7em,itemsep=0.2em,parsep=0pt,topsep=0.25em]
  \item[$\mathrm{step}_1$] Under the antecedent of $\symbHF$,
  $\symbpf_3,\symbpf_4,\symbpf_5\Rightarrow\varphi_1$, where
  $\varphi_1=\mathsf{ChangesFromTo}(\mathit{water},\allowbreak
  \mathit{liquid},\allowbreak\mathit{solid})$.
  \item[$\mathrm{step}_2$]
  $\{\varphi_1,\symbbridge_{\mathrm{align}}\}\Rightarrow\varphi_2$, where
  $\varphi_2=\mathsf{ChangesStateOfMatter}(\mathit{water})$.
  \item[$\mathrm{step}_3$] $\{\varphi_2\}\Rightarrow\symbHF$ by
  implication introduction.
\end{description}
\end{minipage}

\par

The two derivations share the same liquid-to-solid core.  The gold edge uses
$\symbpre_2$ and $\symbpre_6$ to type its natural-language endpoints.  Our formalization names
those endpoints as constants and makes the final lexical weakening explicit;
$\symbpre_1$ is replaced by the local assumption introduced from $\symbHF $. 
\end{treecomparisonbox}

\subsection{Pair Bridge: Alias Resolution through Two-Support Composition}
\label{app:case-folio-pair}

\begin{nlproblem}
\textbf{Dataset:} FOLIO 
\qquad
\textbf{Gold label:} \textsc{True}

\begin{description}[leftmargin=3.4em,labelwidth=2.6em,itemsep=0.15em,parsep=0pt,topsep=0.25em]
  \item[$\symbpre_1$] \textquotedblleft Ailton Silva, born in 1995, is commonly
    known as Ailton.\textquotedblright
  \item[$\symbpre_2$] \textquotedblleft Ailton is a football player who was
    loaned out to Braga.\textquotedblright
  \item[$\symbpre_3$] \textquotedblleft Ailton Silva is a Brazillian footballer who plays for Nautico. \textquotedblright
  \item[$\symbpre_4$] \textquotedblleft Nautico is a football club along with
    Braga.\textquotedblright
  \item[$\symbpre_5$] \textquotedblleft Fluminense is a football club.\textquotedblright
  \item[$\symbhyp$] \textquotedblleft Ailton Silva was loaned out to a football club. \textquotedblright
\end{description}
\end{nlproblem}

\begin{formalizationbox}
\[
\begin{aligned}
\symbpf_{1}:&\
 \mathsf{BornIn}(\mathit{ailtonSilva},\mathit{year1995})\land
 \mathsf{KnownAs}(\mathit{ailtonSilva},\mathit{ailton}),\\
\symbpf_{2}:&\
 \mathsf{FootballPlayer}(\mathit{ailton})\land
 \mathsf{LoanedTo}(\mathit{ailton},\mathit{braga}),\\
\symbpf_{3}:&\
 \mathsf{BrazilianFootBaller}(\mathit{ailtonSilva})\land
 \mathsf{PlaysFor}(\mathit{ailtonSilva}, \mathit{nautico}). \\
\symbpf_{4}:&\
 \mathsf{FootballClub}(\mathit{nautico})\land
 \mathsf{FootballClub}(\mathit{braga}). \\
\symbpf_{5}:&\
 \mathsf{FootballClub}(\mathit{flumninense}). \\
\mathrm{\symbHF}:&\
\exists x\bigl(\mathsf{FootballClub}(x)\land
\mathsf{LoanedTo}(\mathit{ailtonSilva},x)\bigr).
\end{aligned}
\]
\end{formalizationbox}

\begin{semanticbridgebox}[Accepted two-support bridge]
\textbf{Support 1.}
\textquotedblleft Ailton Silva is commonly known as Ailton.\textquotedblright

\textbf{Support 2.}
\textquotedblleft Ailton was loaned out to Braga.\textquotedblright

\textbf{Target.}
\textquotedblleft Ailton Silva was loaned out to Braga.\textquotedblright
\[
\begin{aligned}
\symbbridge_{\mathrm{pair}}:\quad
\bigl(&\mathsf{KnownAs}(\mathit{ailtonSilva},\mathit{ailton})\land
       \mathsf{LoanedTo}(\mathit{ailton},\mathit{braga})\bigr)\\[-0.2em]
&\rightarrow\mathsf{LoanedTo}(\mathit{ailtonSilva},\mathit{braga}).
\end{aligned}
\]
\textbf{Manual audit and Gate scope.}
The first support explicitly fixes the two names to the same person in this
discourse; the second transfers an unchanged loan relation. 
\end{semanticbridgebox}

\begin{proofsearchbox}
Using $\mathit{braga}$ as the existential witness,
\[
\begin{aligned}
\symbHF
&\xrightarrow[x\mapsto\mathit{braga}]{\exists,\,\land}
 \{\mathsf{FootballClub}(\mathit{braga}),
   \mathsf{LoanedTo}(\mathit{ailtonSilva},\mathit{braga})\}\\
&\xrightarrow{\symbbridge_{\mathrm{pair}}}
 \left\{\begin{array}{l}
 \mathsf{FootballClub}(\mathit{braga}),\\[-0.15em]
 \mathsf{KnownAs}(\mathit{ailtonSilva},\mathit{ailton}),\\[-0.15em]
 \mathsf{LoanedTo}(\mathit{ailton},\mathit{braga})
 \end{array}\right\}
 \xrightarrow{\symbpf_{4},\,\symbpf_{1},\,\symbpf_{2}}\checkmark .
\end{aligned}
\]
The replay dependency core is exactly $\symbpf_1$, $\symbpf_2$, $\symbpf_4$, and the pair bridge.
\end{proofsearchbox}

\subsection{Universal Alignment: Relational Weakening under a Universal Goal}
\label{app:case-entailmentbank-forall}

\begin{nlproblem}
\textbf{Dataset:} EntailmentBank
\qquad
\textbf{Gold label:} \textsc{True}

\begin{description}[leftmargin=3.4em,labelwidth=2.6em,itemsep=0.15em,parsep=0pt,topsep=0.25em]
  \item[$\symbpre_1$] \textquotedblleft Vibrations are a source of sound.\textquotedblright
  \item[$\symbpre_2$] \textquotedblleft Plucking a string can cause that string to vibrate.\textquotedblright
  \item[$\symbhyp$] \textquotedblleft The vibrations of a string are a source of sound.\textquotedblright
\end{description}
\end{nlproblem}

\begin{formalizationbox}
\[
\begin{aligned}
\symbpf_{1}:&\
 \forall z\bigl(\mathsf{Vibration}(z)\rightarrow
                  \mathsf{SourceOfSound}(z)\bigr),\\
\symbpf_{2}:&\
 \forall x\forall y\bigl(
   \mathsf{String}(x)\land\mathsf{Pluck}(x,y)
   \rightarrow\mathsf{CauseToVibrate}(y,x)\bigr),\\
\symbHF:&\
 \forall x\forall y\bigl(
   \mathsf{String}(x)\land\mathsf{VibrationOf}(y,x)
   \rightarrow\mathsf{SourceOfSound}(y)\bigr).
\end{aligned}
\]
\end{formalizationbox}

\begin{semanticbridgebox}[Accepted alignment bridge]
\textbf{Local support.}
\textquotedblleft $y$ is a vibration of $x$.\textquotedblright

\textbf{Local target.}
\textquotedblleft $y$ is a vibration.\textquotedblright
\[
\symbbridge_{\mathrm{align}}:\quad
\forall x\forall y\bigl(
  \mathsf{VibrationOf}(y,x)\rightarrow\mathsf{Vibration}(y)\bigr).
\]
\textbf{Manual audit.}
This is strict relational weakening: being a vibration \emph{of} an object
entails being a vibration.   
\end{semanticbridgebox}

\begin{proofsearchbox}
Introducing eignvariables $\alpha, \beta$ and assume
$\mathsf{String}(\alpha)\land\mathsf{VibrationOf}(\beta,\alpha)$:
\[
\symbHF
\xrightarrow{\forall,\forall,\rightarrow\text{-intro}}
 \{\mathsf{SourceOfSound}(\beta)\}
 \xrightarrow{\symbpf_{1}}
 \{\mathsf{Vibration}(\beta)\}
 \xrightarrow{\symbbridge_{\mathrm{align}}}
 \{\mathsf{VibrationOf}(\beta, \alpha)\}
 \xrightarrow{\mathrm{assumption}}\checkmark .
\]
The same eigenvariables $\alpha, \beta$ are preserved throughout; no fact about a
fixed string or vibration is generalized.  Vampire replay uses P1 and the
bridge, and removal of the bridge reopens the goal.
\end{proofsearchbox}

\begin{treecomparisonbox}
\begin{minipage}[t]{0.48\linewidth}\vspace{0pt}\raggedright
\textbf{Benchmark gold tree.}
\begin{description}[leftmargin=4.4em,labelwidth=3.7em,itemsep=0.2em,parsep=0pt,topsep=0.25em]
  \item[$\mathrm{step}_1$]
  $\{\symbpre_{1},\symbpre_{2}\}\Rightarrow\symbhyp$.
\end{description}
The benchmark treats the plucking scenario and the general source-of-sound
fact as one joint natural-language explanation.
\end{minipage}\hfill
\begin{minipage}[t]{0.48\linewidth}\vspace{0pt}\raggedright
\textbf{Our grounding derivation.}
\begin{description}[leftmargin=4.4em,labelwidth=3.7em,itemsep=0.2em,parsep=0pt,topsep=0.25em]
  \item[$\mathrm{step}_1$] Introduce arbitrary $\alpha,\beta$ and assume
  the antecedent of $\symbHF$, yielding
  $\varphi_1=\mathsf{VibrationOf}(\beta,\alpha)$.
  \item[$\mathrm{step}_2$]
  $\{\varphi_1,\symbbridge_{\mathrm{align}}\}\Rightarrow\varphi_2$, where
  $\varphi_2=\mathsf{Vibration}(\beta)$.
  \item[$\mathrm{step}_3$] $\{\varphi_2,\symbpf_1\}\Rightarrow\symbHF$
  by universal and implication introduction.
\end{description}
\end{minipage}

\par

The formal antecedent already supplies the vibration-of relation, so $\symbpf_2$'s
$\mathsf{CauseToVibrate}$ predicate is not required by the replay.  Thus the
gold edge uses $\symbpre_1$ and $\symbpre_2$, whereas the certified formal core uses $\symbpf_1$ and the
explicit lexical bridge.  Gold and formal dependencies are compared here
rather than presented as identical.
\end{treecomparisonbox}

\subsection{Universal Alignment: A Solver-Derived Existential Residual}
\label{app:case-entailmentbank-residual}

\begin{nlproblem}
\textbf{Dataset:} EntailmentBank
\qquad
\textbf{Gold label:} \textsc{True}

\begin{description}[leftmargin=3.4em,labelwidth=2.6em,itemsep=0.13em,parsep=0pt,topsep=0.25em]
  \item[$\symbpre_1$] \textquotedblleft Trees require a certain thickness of soil to grow.\textquotedblright
  \item[$\symbpre_2$] \textquotedblleft A tree is a kind of plant.\textquotedblright
  \item[$\symbpre_3$] \textquotedblleft A plant is a kind of organism.\textquotedblright
  \item[$\symbpre_4$] \textquotedblleft The decrease of something required by an
    organism has a negative impact on that organism's survival.\textquotedblright
  \item[$\symbpre_5$] \textquotedblleft Drought decreases the thickness of soil.\textquotedblright
  \item[$\symbhyp$] \textquotedblleft Drought can cause harm to trees by decreasing the thickness of soil.\textquotedblright
\end{description}
\end{nlproblem}

\begin{formalizationbox}
Let $d=\mathit{drought}$ and $s=\mathit{soilThickness}$.
\[
\begin{aligned}
\symbpf_{1}:&\ \forall x\bigl(\mathsf{Tree}(x)\to\mathsf{Require}(x,s)\bigr),\\
\symbpf_{2}:&\ \forall x\bigl(\mathsf{Tree}(x)\to\mathsf{Plant}(x)\bigr),\\
\symbpf_{3}:&\ \forall x\bigl(\mathsf{Plant}(x)\to\mathsf{Organism}(x)\bigr),\\
\symbpf_{4}:&\ \forall x\forall y\forall z\Bigl(
  \mathsf{Organism}(x)\land\mathsf{Require}(x,y)\land\mathsf{Decrease}(z,y)\\[-0.2em]
&\hspace{9.2em}\to\mathsf{NegativeImpactOnSurvival}(z,x)\Bigr),\\
\symbpf_{5}:&\ \mathsf{Decrease}(d,s),\\
\symbHF:&\ \forall x\Bigl(\mathsf{Tree}(x)\to
  \bigl(\mathsf{Decrease}(d,s)\land\mathsf{CauseHarm}(d,x)\bigr)\Bigr).
\end{aligned}
\]
\end{formalizationbox}

\begin{semanticbridgebox}[Accepted universal alignment bridge]
\textbf{Local support.}
\textquotedblleft Drought has a negative impact on the survival of an arbitrary
tree $\alpha$.\textquotedblright

\textbf{Local target.}
\textquotedblleft Drought causes harm to that same tree $\alpha$.\textquotedblright
\[
\symbbridge_{\forall}:\quad
\forall x\bigl(
  \mathsf{NegativeImpactOnSurvival}(d,x)\to\mathsf{CauseHarm}(d,x)
\bigr).
\]
\textbf{Manual audit.}
The bridge weakens a negative impact on an organism's survival to harm. 
\end{semanticbridgebox}

\begin{proofsearchbox}
After introducing eignvariable $\alpha$ and assuming $\mathsf{Tree}(\alpha)$, P4 exposes
the solver-derived residual
\[
\rho(\alpha)=\exists y\Bigl(
  \mathsf{Decrease}(d,y)\land\mathsf{Organism}(\alpha)\land\mathsf{Require}(\alpha,y)
\Bigr).
\]
The exact prover chooses $y:=s$, and the two algorithms compose as follows:
\[
\begin{aligned}
\symbHF
&\xrightarrow{\forall,\to,\land}
 \{\mathsf{Decrease}(d,s),\mathsf{CauseHarm}(d,\alpha)\}\\
&\xrightarrow{\symbbridge_{\forall},\,\symbpf_{4}[x\mapsto \alpha,y\mapsto s,z\mapsto d]}
 \{\mathsf{Decrease}(d,s),\mathsf{Organism}(\alpha),\mathsf{Require}(\alpha,s)\},\\
\mathsf{Organism}(\alpha)
&\xrightarrow{\symbpf_{3}}\{\mathsf{Plant}(\alpha)\}
 \xrightarrow{\symbpf_{2}}\{\mathsf{Tree}(\alpha)\}
 \xrightarrow{\mathrm{assumption}}\checkmark,\\
\mathsf{Require}(\alpha,s)
&\xrightarrow{\symbpf_{1}}\{\mathsf{Tree}(\alpha)\}
 \xrightarrow{\mathrm{assumption}}\checkmark,
\qquad
\mathsf{Decrease}(d,s)\xrightarrow{\symbpf_{5}}\checkmark.
\end{aligned}
\]
All five source facts and $\symbbridge_{\forall}$ occur in the final Vampire
replay; the bridge is subset-minimal and the augmented theory is consistent.
\end{proofsearchbox}

\begin{treecomparisonbox}
\begin{minipage}[t]{0.48\linewidth}\vspace{0pt}\raggedright
\textbf{Benchmark gold tree.}
\begin{description}[leftmargin=4.4em,labelwidth=3.7em,itemsep=0.2em,parsep=0pt,topsep=0.25em]
  \item[$\mathrm{step}_1$] $\{\symbpre_{2},\symbpre_{3}\}\Rightarrow
  \mathit{int}_1$: a tree is
  an organism.
  \item[$\mathrm{step}_2$] $\{\mathit{int}_1,\symbpre_{1}\}\Rightarrow
  \mathit{int}_2$: trees are organisms requiring soil thickness.
  \item[$\mathrm{step}_3$] $\{\mathit{int}_2,\symbpre_{4}\}\Rightarrow
  \mathit{int}_3$: decreasing soil thickness can harm trees.
  \item[$\mathrm{step}_4$] $\{\mathit{int}_3,\symbpre_{5}\}\Rightarrow
  \symbhyp$.
\end{description}
\end{minipage}\hfill
\begin{minipage}[t]{0.48\linewidth}\vspace{0pt}\raggedright
\textbf{Our grounding derivation.}
\begin{description}[leftmargin=4.4em,labelwidth=3.7em,itemsep=0.2em,parsep=0pt,topsep=0.25em]
  \item[$\mathrm{step}_1$] $\{\symbpf_2,\symbpf_3\}\Rightarrow\varphi_1$,
  where $\varphi_1=\mathsf{Organism}(\alpha)$.
  \item[$\mathrm{step}_2$] $\{\symbpf_1\}\Rightarrow\varphi_2$, where
  $\varphi_2=\mathsf{Require}(\alpha,s)$.
  \item[$\mathrm{step}_3$]
  $\{\varphi_1,\varphi_2,\symbpf_4,\symbpf_5\}\Rightarrow\varphi_3$, where
  $\varphi_3=\mathsf{NegativeImpactOnSurvival}(d,\alpha)$.
  \item[$\mathrm{step}_4$]
  $\{\varphi_3,\symbbridge_{\forall}\}\Rightarrow\mathsf{CauseHarm}(d,\alpha)$;
  conjunction and universal introduction derive $\symbHF$.
\end{description}
\end{minipage}

\par

The dependency DAGs are nearly isomorphic.  Our derivation only makes explicit
the lexical step from ``negative impact on survival'' to ``harm,'' which the
third gold edge leaves implicit.
\end{treecomparisonbox}

\subsection{Instantiated Alignment: A Long Refutation through Lexical Paraphrase}
\label{app:case-proverqa-alignment}

\begin{nlproblem}
\textbf{Dataset:} ProverQA
\qquad
\textbf{Gold label:} \textsc{False}
\par\smallskip
\begin{minipage}[t]{0.485\linewidth}\vspace{0pt}\raggedright
\begin{description}[leftmargin=3.4em,labelwidth=2.6em,itemsep=0.1em,parsep=0pt,topsep=0.2em]
  \item[$\symbpre_1$] Hunter uses bait or knows ictiobus.
  \item[$\symbpre_2$] Hunter is not skilled.
  \item[$\symbpre_3$] If Hunter can read the water, then he is either skilled
  or experienced, but not both.
  \item[$\symbpre_4$] Hunter does not understand currents.
  \item[$\symbpre_5$] If Hunter knows ictiobus, then he either reads the water
  or understands currents, but not both.
  \item[$\symbpre_6$] Hunter either catches fish or is successful.
  \item [$\symbhyp$] Hunter is an unsuccessful fisherman.
\end{description}
\end{minipage}\hfill
\begin{minipage}[t]{0.485\linewidth}\vspace{0pt}\raggedright
\begin{description}[leftmargin=3.4em,labelwidth=2.6em,itemsep=0.1em,parsep=0pt,topsep=0.2em]
  \item[$\symbpre_7$] Hunter travels rivers or knows ictiobus.
  \item[$\symbpre_8$] Hunter knows the river.
  \item[$\symbpre_9$] Every fisherman is either successful or unsuccessful,
  but not both.
  \item[$\symbpre_{10}$] If Hunter is patient, then he is either adventurous or
  can read the water, but not both.
  \item[$\symbpre_{11}$] Hunter does not use bait.
  \item[$\symbpre_{12}$] If Hunter knows the river, then he either has experience
  or catches fish, but not both.
\end{description}
\end{minipage}
\par\smallskip
\end{nlproblem}

\begin{formalizationbox}[Grounding autoformalization (constant $h$ = Hunter)]
\[
\begin{aligned}
\symbpf_{1}:&\ \mathsf{UsesBait}(h)\lor\mathsf{KnowsIctiobus}(h),\\
\symbpf_{2}:&\ \neg\mathsf{Skilled}(h),\\
\symbpf_{3}:&\ \mathsf{CanReadWater}(h)\to
  (\mathsf{Skilled}(h)\oplus\mathsf{Experienced}(h)),\\
\symbpf_{4}:&\ \neg\mathsf{UnderstandsCurrents}(h),\\
\symbpf_{5}:&\ \mathsf{KnowsIctiobus}(h)\to
  (\mathsf{CanReadWater}(h)\oplus\mathsf{UnderstandsCurrents}(h)),\\
\symbpf_{6}:&\ \mathsf{CatchesFish}(h)\oplus\mathsf{Successful}(h),\\
\symbpf_{7}:&\ \mathsf{TravelsRivers}(h)\lor\mathsf{KnowsIctiobus}(h),\\
\symbpf_{8}:&\ \mathsf{KnowsRiver}(h),\\
\symbpf_{9}:&\ \forall x\bigl(\mathsf{Fisherman}(x)\to
  (\mathsf{Successful}(x)\oplus\mathsf{Unsuccessful}(x))\bigr),\\
\symbpf_{10}:&\ \mathsf{Patient}(h)\to
  (\mathsf{Adventurous}(h)\oplus\mathsf{CanReadWater}(h)),\\
\symbpf_{11}:&\ \neg\mathsf{UsesBait}(h),\\
\symbpf_{12}:&\ \mathsf{KnowsRiver}(h)\to
  (\mathsf{HasExperience}(h)\oplus\mathsf{CatchesFish}(h)),\\
\symbHF:&\ \mathsf{Unsuccessful}(h)\land\mathsf{Fisherman}(h).
\end{aligned}
\]
\end{formalizationbox}

\begin{semanticbridgebox}[Accepted instantiated alignment bridge]
\textbf{Local support.}
\textquotedblleft Hunter is experienced.\textquotedblright

\textbf{Local target.}
\textquotedblleft Hunter has experience.\textquotedblright
\[
\symbbridge_{\mathrm{align}}:\quad
\mathsf{Experienced}(h)\to\mathsf{HasExperience}(h).
\]
\textbf{Manual audit and evidence scope.}
The support directionally entails the target under an ordinary reading. 
\end{semanticbridgebox}

\begin{proofsearchbox}
For the false label, the refutation target is
$\neg \symbHF \equiv\neg\mathsf{Unsuccessful}(h)\lor
\neg\mathsf{Fisherman}(h)$.  The arrows summarize a solver-derived backward
dependency trace; braces list sufficient residual obligations that remain for
recursive search:
\[
\begin{aligned}
\neg \symbHF
&\xrightarrow{\symbpf_{9}[x\mapsto h]}
 \{\mathsf{Successful}(h)\},\\
\mathsf{Successful}(h)
&\xrightarrow{\symbpf_{6}}
 \{\neg\mathsf{CatchesFish}(h)\},\\
\neg\mathsf{CatchesFish}(h)
&\xrightarrow{\symbpf_{12}}
 \{\mathsf{HasExperience}(h),\mathsf{KnowsRiver}(h)\},\\
\mathsf{HasExperience}(h)
&\xrightarrow[\symbbridge_{\mathrm{align}}]{\symbpf_{3}}
 \{\mathsf{CanReadWater}(h),\neg\mathsf{Skilled}(h)\},\\
\mathsf{CanReadWater}(h)
&\xrightarrow{\symbpf_{5}}
 \{\mathsf{KnowsIctiobus}(h),\neg\mathsf{UnderstandsCurrents}(h)\},\\
\mathsf{KnowsIctiobus}(h)
&\xrightarrow{\symbpf_{1}}
 \{\neg\mathsf{UsesBait}(h)\}
 \xrightarrow{\symbpf_{11}}\checkmark.
\end{aligned}
\]
The remaining side obligations discharged directly by $\symbpf_8$, $\symbpf_2$, and $\symbpf_4$.  Thus the
alignment is proposed only when backward search reaches
$\mathsf{HasExperience}(h)$: $\symbpre_3$ supplies the local support
$\mathsf{Experienced}(h)$, while its two solver-derived residuals are proved
recursively.
\end{proofsearchbox}

\subsection{Two-Bridge Composition: Grounding Typing plus Instantiated Alignment}
\label{app:case-proverqa-two-bridge}

\begin{nlproblem}
\footnotesize
\textbf{Dataset:} ProverQA
\qquad
\textbf{Gold label:} \textsc{False}
\par\smallskip
\begin{minipage}[t]{0.485\linewidth}\vspace{0pt}\raggedright
\begin{description}[leftmargin=3.4em,labelwidth=2.6em,itemsep=0.1em,parsep=0pt,topsep=0.2em]
  \item[$\symbpre_1$] Kehlani thrives in change.
  \item[$\symbpre_2$] If Kehlani has complex social bonds, then she is either
  resourceful or intelligent, but not both.
  \item[$\symbpre_3$] A leech either prioritizes its own survival or respects
  the needs of others, but not necessarily both.
  \item[$\symbpre_4$] Kehlani does not prioritize her own survival.
  \item[$\symbpre_5$] If Kehlani is intelligent, then she either cares for her
  host or protects the ecosystem, but not both.
  \item[$\symbpre_6$] Kehlani does not care for her host.
  \item[$\symbpre_7$] If Kehlani maintains balance in her ecosystem, then she
  is either adaptable or resourceful, but not both.
  \item[$\symbpre_8$] Kehlani does not adjust her behavior.
  \item[$\symbpre_9$] If Kehlani lives with crayfish and respects their needs,
  then she has complex social bonds.
  \item[$\symbhyp$] Kehlani does not protect the ecosystem.
\end{description}
\end{minipage}\hfill
\begin{minipage}[t]{0.485\linewidth}\vspace{0pt}\raggedright
\begin{description}[leftmargin=3.4em,labelwidth=2.6em,itemsep=0.1em,parsep=0pt,topsep=0.2em]
  \item[$\symbpre_{10}$] All leeches that are sensitive to their environment are
  adaptable and have strong instincts.
  \item[$\symbpre_{11}$] If Kehlani either adjusts her behavior or thrives in
  change (but not both), then she is adaptable.
  \item[$\symbpre_{12}$] Kehlani is cooperative.
  \item[$\symbpre_{13}$] Kehlani communicates effectively.
  \item[$\symbpre_{14}$] Kehlani maintains balance in her ecosystem.
  \item[$\symbpre_{15}$] If Kehlani forms long-term attachments or shows empathy
  towards others, then she can have complex social bonds.
  \item[$\symbpre_{16}$] If Kehlani is cooperative, then she lives with crayfish
  and communicates effectively.
  \item[$\symbpre_{17}$] Jamir does not adjust her behavior.
  \item[$\symbpre_{18}$] If Princeton is intelligent, then she either cares for
  her host or protects the ecosystem, but not both.
\end{description}
\end{minipage}
\par\smallskip
\end{nlproblem}

\begin{formalizationbox}[Grounding autoformalization (constants $k$, $j$, $p$)]
\footnotesize
Let $k=\mathit{kehlani}$, $j=\mathit{jamir}$, and
$p=\mathit{princeton}$.  The grounding constant table assigns all three
the entity type \emph{leech}; in particular, $k:\emph{leech}$.
\begingroup
\allowdisplaybreaks[4]
\setlength{\jot}{0.12em}
\begin{align*}
\symbpf_{1}:&\ \mathsf{ThriveInChange}(k),\\
\symbpf_{2}:&\ \mathsf{HasComplexSocialBonds}(k)\to
 \bigl(\mathsf{Resourceful}(k)\oplus\mathsf{Intelligent}(k)\bigr),\\
\symbpf_{3}:&\ \forall x\bigl(\mathsf{Leech}(x)\to
 \bigl(\mathsf{PrioritizeOwnSurvival}(x)\oplus
 \mathsf{RespectNeedsOfOthers}(x)\bigr)\bigr),\\
\symbpf_{4}:&\ \neg\mathsf{PrioritizeOwnSurvival}(k),\\
\symbpf_{5}:&\ \mathsf{Intelligent}(k)\to
 \bigl(\mathsf{CareForHost}(k)\oplus\mathsf{ProtectEcosystem}(k)\bigr),\\
\symbpf_{6}:&\ \neg\mathsf{CareForHost}(k),\\
\symbpf_{7}:&\ \mathsf{MaintainBalanceInEcosystem}(k)\to
 \bigl(\mathsf{Adaptable}(k)\oplus\mathsf{Resourceful}(k)\bigr),\\
\symbpf_{8}:&\ \neg\mathsf{AdjustBehavior}(k),\\
\symbpf_{9}:&\ \bigl(\mathsf{LiveWithCrayfish}(k)\land
 \mathsf{RespectsTheirNeeds}(k)\bigr)\to
 \mathsf{HasComplexSocialBonds}(k),\\
\symbpf_{10}:&\ \forall x\bigl(\mathsf{Leech}(x)\land
 \mathsf{SensitiveToEnvironment}(x)\to\\[-0.15em]
&\quad \mathsf{Adaptable}(x)\land\mathsf{StrongInstincts}(x)\bigr),\\
\symbpf_{11}:&\ \bigl(\mathsf{AdjustBehavior}(k)\oplus
 \mathsf{ThriveInChange}(k)\bigr)\to\mathsf{Adaptable}(k),\\
\symbpf_{12}:&\ \mathsf{Cooperative}(k),\\
\symbpf_{13}:&\ \mathsf{CommunicateEffectively}(k),\\
\symbpf_{14}:&\ \mathsf{MaintainBalanceInEcosystem}(k),\\
\symbpf_{15}:&\ \bigl(\mathsf{FormLongTermAttachments}(k)\lor
 \mathsf{ShowEmpathyTowardsOthers}(k)\bigr)\to\\[-0.15em]
&\quad \mathsf{CanHaveComplexSocialBonds}(k),\\
\symbpf_{16}:&\ \mathsf{Cooperative}(k)\to
 \bigl(\mathsf{LiveWithCrayfish}(k)\land
 \mathsf{CommunicateEffectively}(k)\bigr),\\
\symbpf_{17}:&\ \neg\mathsf{AdjustBehavior}(j),\\
\symbpf_{18}:&\ \mathsf{Intelligent}(p)\to
 \bigl(\mathsf{CareForHost}(p)\oplus\mathsf{ProtectEcosystem}(p)\bigr),\\[0.15em]
\symbHF :&\ \neg\mathsf{ProtectEcosystem}(k).
\end{align*}
\endgroup
\end{formalizationbox}

\begin{semanticbridgebox}[Accepted two-bridge set]
\textbf{Bridge 1: contextual type-to-predicate materialization.}
During autoformalization, the grounding table assigns $k$ the
entity type \emph{leech}.  A separate contextual-background check accepts
the contextual bridge
$\symbbridge_{\mathrm{type}}:\mathsf{Leech}(k)$. 
\smallskip

\textbf{Bridge 2: instantiated lexical alignment.}
\textbf{Local support:}
\textquotedblleft Kehlani respects the needs of others.\textquotedblright
\quad

\textbf{Local target:}
\textquotedblleft Kehlani respects their needs.\textquotedblright
\[
\symbbridge_{\mathrm{align}}:\quad
\mathsf{RespectNeedsOfOthers}(k)\to\mathsf{RespectsTheirNeeds}(k).
\]
The two clauses are a directional paraphrase with the same subject.
\end{semanticbridgebox}
\begin{proofsearchbox}
For the false label, backward search starts from
$\neg \symbHF \equiv\mathsf{ProtectEcosystem}(k)$.  Braces again denote residual
obligations, rather than forward-derived facts:
\[
\begin{aligned}
\neg \symbHF
&\xrightarrow{\symbpf_{5}}
 \{\mathsf{Intelligent}(k),\neg\mathsf{CareForHost}(k)\},\\
\mathsf{Intelligent}(k)
&\xrightarrow{\symbpf_{2}}
 \{\mathsf{HasComplexSocialBonds}(k),\neg\mathsf{Resourceful}(k)\},\\
\neg\mathsf{Resourceful}(k)
&\xrightarrow{\symbpf_{7}}
 \{\mathsf{Adaptable}(k),\mathsf{MaintainBalanceInEcosystem}(k)\},\\
\mathsf{Adaptable}(k)
&\xrightarrow{\symbpf_{11}}
 \{\mathsf{ThriveInChange}(k),\neg\mathsf{AdjustBehavior}(k)\},\\
\mathsf{HasComplexSocialBonds}(k)
&\xrightarrow{\symbpf_{9}}
 \{\mathsf{LiveWithCrayfish}(k),\mathsf{RespectsTheirNeeds}(k)\},\\
\mathsf{LiveWithCrayfish}(k)
&\xrightarrow{\symbpf_{16}}
 \{\mathsf{Cooperative}(k)\},\\
\mathsf{RespectsTheirNeeds}(k)
&\xrightarrow[\symbbridge_{\mathrm{align}}]{\symbpf_{3}[x\mapsto k]}
 \{\mathsf{Leech}(k),\neg\mathsf{PrioritizeOwnSurvival}(k)\},\\
\mathsf{Leech}(k)
&\xrightarrow{\symbbridge_{\mathrm{type}}}\checkmark.
\end{aligned}
\]
$\symbpf_6$, $\symbpf_{14}$, $\symbpf_1$, $\symbpf_8$, $\symbpf_{12}$, and $\symbpf_4$ discharge the side obligations.  Retrieval proposes
$\symbbridge_{\mathrm{align}}$ only at the unresolved
$\mathsf{RespectsTheirNeeds}(k)$; its $\symbpf_3$ residual then exposes the second
unresolved obligation $\mathsf{Leech}(k)$, discharged by the contextual
materialization $\symbbridge_{\mathrm{type}}$. 
\end{proofsearchbox}
\clearpage

\section{Proof of Soundness}
\label{app:recursive-soundness}

\newtheorem{searchlemma}{Lemma}

\begin{searchlemma}[Existential decomposition]
\label{lem:search-existential}
For $\phi=\exists x.\,\psi$, let $\symbBridge$ be the bridge set
returned by a recursive call for an admissible instance
$\psi[\theta]\in\textnormal{\textsc{Inst}}(\psi,\symbSymTab)$.
If ${\symbSolver(\symbPF\cup\symbBridge,\psi[\theta])=\textnormal{\textsc{Proved}}}$,
then ${\symbSolver(\symbPF\cup\symbBridge,\phi)=\textnormal{\textsc{Proved}}}$.
\end{searchlemma}
\begin{proof}
Apply existential introduction with the witness $\theta$'s bridge set.
\end{proof}

\begin{searchlemma}[Universal decomposition]
\label{lem:search-universal}
For $\phi=\forall x.\,\psi$, introduce a fresh eigenvariable
$\alpha$ and let $\symbBridge$ be the bridge set returned for
$\psi[x\mapsto\alpha]$.  Each bridge involving $\alpha$ is
universally quantified over the corresponding variable and accepted by Gate
with that universal scope.  If
${\symbSolver(\symbPF\cup\symbBridge,\psi[x\mapsto\alpha])=\textnormal{\textsc{Proved}}}$,
then ${\symbSolver(\symbPF\cup\symbBridge,\phi)=\textnormal{\textsc{Proved}}}$.
\end{searchlemma}
\begin{proof}
The relevant bridges are asserted for every admissible assignment to the
variable represented by $\alpha$.  Freshness and universal closure ensure
that the assumptions do not depend on a particular value of $\alpha$.
Universal introduction therefore extends the subproof of
$\psi[x\mapsto\alpha]$ to a proof of $\forall x.\,\psi$, using
the same bridge set.
\end{proof}

\begin{searchlemma}[Conjunctive decomposition]
\label{lem:search-conjunction}
For $\phi=\phi_1\land\phi_2$, let $\symbBridge_1$ and
$\symbBridge_2$ be the bridge sets returned by the two recursive calls.
If ${\symbSolver(\symbPF\cup\symbBridge_i,\phi_i)=\textnormal{\textsc{Proved}}}$
for $i=1,2$, then
their merged set $\symbBridge=\symbBridge_1\cup\symbBridge_2$ satisfies
${\symbSolver(\symbPF\cup\symbBridge,\phi)=\textnormal{\textsc{Proved}}}$.
\end{searchlemma}
\begin{proof}
Combine the two subproofs by conjunction introduction. 
\end{proof}

\begin{searchlemma}[Disjunctive decomposition]
\label{lem:search-disjunction}
For $\phi=\phi_1\lor\phi_2$, select any successful branch
$i\in\{1,2\}$ with returned bridge set $\symbBridge_i$.
If ${\symbSolver(\symbPF\cup\symbBridge_i,\phi_i)=\textnormal{\textsc{Proved}}}$,
then the selected set $\symbBridge=\symbBridge_i$ satisfies
${\symbSolver(\symbPF\cup\symbBridge,\phi)=\textnormal{\textsc{Proved}}}$.
\end{searchlemma}
\begin{proof}
Apply disjunction introduction to the selected subproof, retaining only its
bridge set.
\end{proof}

\begin{searchlemma}[Bridge identification]
\label{lem:search-bridge}
If Algorithm~\ref{alg:grounding-retrieval} yields
$(\symbBridge,\symbobligation)$ for $\phi$, 
${\symbSolver(\symbPF\cup\symbBridge_{\symbobligation},\symbobligation)
=\textnormal{\textsc{Proved}}}$ with a Gate-accepted bridge set
$\symbBridge_{\symbobligation}$, then
\begin{equation*}
\symbSolver(\symbPF\cup\symbBridge\cup\symbBridge_{\symbobligation},\phi)
=\textnormal{\textsc{Proved}}
\quad\land\quad
\operatorname{Gate}(\symbBridge\cup\symbBridge_{\symbobligation},\symbSymTab)
=\textnormal{\textsc{Accepted}}.
\end{equation*}
\end{searchlemma}
\begin{proof}
The yield statement requires Gate acceptance.  The instantiated premise set
$\symbInst$ follows from $\symbPF$.  By the abduction condition in
Section~\ref{sec:proof-completion}, the instantiated premises and the residual subproof
jointly establish the selected support $\Sigma$. 
\end{proof}

\begin{theorem}[Soundness of successful search]
\label{thm:recursive-search-soundness}
If Algorithm~\ref{alg:direct-search} returns a bridge set $\symbBridge$
for a goal $\symbgoal$, then $\symbBridge$ satisfies both criteria in \Eqref{eq:accepted-completion}:
\begin{equation*}
\symbSolver(\symbPF\cup\symbBridge, \symbgoal) = \textsc{Proved}
\quad\land\quad
\operatorname{Gate}(\symbBridge, \symbSymTab) = \textsc{Accepted}.
\end{equation*}
\end{theorem}

\begin{proof}
We prove by induction on the successful recursive derivation that each successful call
$\Call{Prove}{\phi,\symbAncestor,\symbSymTab}$ returns a Gate-accepted
bridge set under which the solver can discharge $\phi$.

\emph{Base case.}
The solver directly proves $\phi$ from $\symbPF$.  The returned
bridge set is empty, so Gate acceptance is vacuous.

\emph{Inductive step.}
Assume the claim for the successful recursive subcalls.  Normalization
preserves equivalence, so it suffices to discharge the normalized obligation.
Its four logical decomposition cases are as follows.
\begin{enumerate}[label=(\roman*),leftmargin=2.5em,itemsep=0.35em,parsep=0pt,topsep=0.4em]
\item $\phi=\exists x.\,\psi$.
A recursive call succeeds for an admissible instance $\psi[\theta]$.
The induction hypothesis establishes that instance with accepted bridges,
and Lemma~\ref{lem:search-existential} discharges $\phi$.

\item $\phi=\forall x.\,\psi$.
The recursive call succeeds for $\psi[x\mapsto\alpha]$, with
$\alpha$ recorded as arbitrary in the extended grounding table.
The induction hypothesis establishes the body with accepted bridges;
those involving $\alpha$ retain their universal scope.
Lemma~\ref{lem:search-universal} discharges $\phi$.

\item $\phi=\phi_1\land\phi_2$.
Both recursive calls must succeed.  By the induction hypothesis, their
returned sets $\symbBridge_1$ and $\symbBridge_2$ contain accepted
bridges and establish $\phi_1$ and $\phi_2$, respectively.
Lemma~\ref{lem:search-conjunction} discharges $\phi$ under the merged set.

\item $\phi=\phi_1\lor\phi_2$.
At least one recursive call succeeds.  The induction hypothesis establishes
the disjunct of any selected successful branch with its accepted bridge set
$\symbBridge_i$.  Lemma~\ref{lem:search-disjunction} discharges $\phi$
with $\symbBridge=\symbBridge_i$.

\end{enumerate}

If no logical decomposition applies, Algorithm~\ref{alg:grounding-retrieval}
yields $(\symbBridge,\symbobligation)$, and Algorithm~\ref{alg:direct-search}
recursively proves $\symbobligation$.  The induction hypothesis supplies
its proof and accepted bridge set $\symbBridge_{\symbobligation}$.
Lemma~\ref{lem:search-bridge} then discharges $\phi$ under
$\symbBridge\cup\symbBridge_{\symbobligation}$, whose bridges are
accepted by that lemma and the induction hypothesis.
Thus every successful return supplies a symbolic proof and accepted bridges.
Taking $\phi=\symbgoal$ gives Equation~\ref{eq:accepted-completion}.
\end{proof}

\section{Dataset Details}
\label{app:datasets}

\paragraph{FOLIO.}
FOLIO \citep{han2024folio} is a human-curated benchmark for natural-language reasoning with first-order logic. Each instance consists of a set of premises and a hypothesis whose logical status must be determined from the corresponding theory. We use the complete official validation split containing 204 instances. The split uses three labels: \textsc{True}, \textsc{False}, and \textsc{Unknown}.

\paragraph{ProofWriter.}
ProofWriter \citep{tafjord2021proofwriter} is a synthetically generated deductive-reasoning benchmark where each instance contains a natural-language theory composed of facts and rules, together with a query. The dataset supports controllable proof depths and both closed- and open-world reasoning. We use the complete 600-instance Depth-5 test split under the open-world assumption. The selected set uses three labels: \textsc{True}, \textsc{False}, and \textsc{Unknown}.

\paragraph{PrOntoQA.}
PrOntoQA \citep{saparov2023language} is a synthetic benchmark for controlled multi-step deductive reasoning over natural-language facts and rules. We use the 500 released test instances from the fictional-entity, five-hop configuration. This configuration uses two labels, \textsc{True} and \textsc{False}, and contains no \textsc{Unknown} instances.

\paragraph{ProverQA.}
ProverQA \citep{qi2025large} is a first-order logical-reasoning benchmark whose instances are generated and validated using symbolic theorem provers. It provides subsets of different difficulty levels according to their reasoning depth and structural complexity. We use the complete 500-instance hard subset of the development set. The split uses three labels: \textsc{True}, \textsc{False}, and \textsc{Unknown}.

\paragraph{EntailmentBank.}
EntailmentBank \citep{dalvi2021explaining} is a naturalistic multi-hop reasoning benchmark that provides supporting facts and structured entailment trees for deriving target hypotheses. We use the complete Task~1 test split containing 340 instances, where the relevant supporting facts are provided as premises. Since all hypotheses in this split are entailed, we evaluate EntailmentBank in a \emph{prove-only} setting.

\section{Failure Analysis}
\label{app:failure-analysis}

We first manually examined failure cases and consolidated recurring causes into five categories; Table~\ref{tab:folio-failure-examples} presents representative examples across datasets. We then applied this taxonomy to all Gemini-3-Flash errors on FOLIO, covering both VPR failures and gold-\textsc{Unknown} cases receiving decisive predictions. Each case was diagnosed by jointly inspecting the original natural language, selected autoformalization, prover trace, candidate bridges, and Gate decision. We classify failures caused by natural-language ambiguity or incorrect gold labels as dataset errors, rather than errors in the downstream reasoning pipeline. The distribution of failure causes is reported in Table~\ref{tab:folio-failure-distribution}.

\begin{table}[!ht]
  \centering
  \small
  \caption{Representative errors used to construct the cross-dataset taxonomy.}
  \label{tab:folio-failure-examples}
  \setlength{\tabcolsep}{3.5pt}
  \renewcommand{\arraystretch}{1.2}
  \begin{tabular}{@{}p{0.18\linewidth}p{0.61\linewidth}p{0.15\linewidth}@{}}
    \toprule
    \raggedright\textbf{Cause} &
    \raggedright\textbf{Representative diagnosis} &
    \raggedright\textbf{Dataset} \tabularnewline
    \midrule
    \raggedright{\bfseries Natural-language ambiguity}
      & \raggedright ``Marvin cannot be from Earth and from Mars'' is formalized as
      $\neg(\mathit{From}(m,e)\land\mathit{From}(m,r))$, meaning that Marvin cannot
      be from both places. The reference reasoning instead assumes $\neg\mathit{From}(m,e)\land\neg\mathit{From}(m,r)$, meaning that Marvin is from neither place.
      & \raggedright\emph{FOLIO} \tabularnewline
    \addlinespace[3pt]
    \raggedright{\bfseries Label error}
      & \raggedright The premise states that ``KO is a mature company’s stock'', whereas the hypothesis is ``KO is a company stock'', The lexical inclusion is direct: a mature company’s stock is a company stock. Accordingly, the gate correctly accepts $\mathit{MatureCompanyStock(ko) \rightarrow \mathit{CompanyStock(ko)}}$. However, the reference label is Unknown, this is therefore a dataset annotation error rather than gate overacceptance.
      & \raggedright\emph{FOLIO} \tabularnewline
    \addlinespace[3pt]
    \raggedright{\bfseries Autoformalization error}
      & \raggedright From ``solid is a state of matter'' and ``an ice cube is a
        solid,'' the hypothesis says that an ice cube is solid in its physical
        state.  The generated conclusion adds
        $\mathit{PhysicalState}(x,x)$, incorrectly making the ice cube itself
        its physical state; the otherwise sufficient
        $\mathit{IceCube}(x)\rightarrow\mathit{Solid}(x)$ cannot prove this
        extra conjunct.
        & \raggedright\emph{EntailmentBank} \tabularnewline
    \addlinespace[3pt]
    \raggedright{\bfseries Bridge/search coverage}
      & \raggedright Peter is taller than Michael, and Michael is taller than every other member of his class. Together with the stated transitivity rule, this implies that Peter is taller than those class members. Refuting ``Peter is shorter than a man in Michael's class'' additionally requires the asymmetry rule $\forall x\forall y,(\mathit{Taller}(x,y)\rightarrow\neg\mathit{Taller}(y,x))$. The current search operators do not propose such reversed-polarity universal bridges.
      & \raggedright\emph{FOLIO} \tabularnewline
    \addlinespace[3pt]
    \raggedright{\bfseries Gate overacceptance}
      & \raggedright The candidate bridge ``Zayn loves nature'' and ``Zayn supports
        conservation.''  implies the obligation ``Zayn cares about the
        environment,'' the gate accepts
        $(\mathit{LovesNature}(z)\land\mathit{SupportsConservation}(z))
        \rightarrow\mathit{CaresAboutEnvironment}(z)$.  This is plausible, but
        not an exception-free entailment; accepting it changes a
        gold-\textsc{Unknown} case to \textsc{False}.
    & \raggedright\emph{ProverQA} \tabularnewline
    \bottomrule
  \end{tabular}
\end{table}

\begin{table}[!ht]\small
    \renewcommand{\arraystretch}{1.1}
    \centering
    \caption{Percentage distribution of primary causes in the Gemini-3-Flash FOLIO audit. Percentages are rounded independently to two decimal places.}
    \label{tab:folio-failure-distribution}
    \begin{tabular}{lc}
    \toprule
    \textbf{Primary cause}      & \textbf{Share} (\%) \\
    \midrule
    Natural-language ambiguity  & 27.03 \\
    Label error                 & 24.32 \\
    Autoformalization error     & 24.32 \\
    Bridge/search coverage      & 16.22 \\
    Gate overacceptance         & 8.11 \\
    \bottomrule
    \end{tabular}
\end{table}

\textbf{Natural-language ambiguity.}
Ambiguity primarily arises from coordination and scope. For example, ``Marvin
cannot be from Earth and from Mars'' admits both a \emph{not-both} reading and
the stronger \emph{neither} reading. We also observe inconsistent inclusive
versus exclusive interpretations of \emph{either \ldots\ or}, a known issue in
FOLIO~\citep{olausson2023linc}.

\textbf{Label error.}
Some cases receive decisive reference labels even though neither the hypothesis nor its negation is derivable under open-world semantics. Similar labeling issues in FOLIO have been documented in prior work~\citep{olausson2023linc,brunello2026fixing}.

\textbf{Autoformalization error.}
Recurring errors include malformed or solver-incompatible syntax, incorrect
implication direction or connective scope, universal--existential quantifier
confusion, and ontology or argument-role fragmentation. The last category is
particularly difficult to repair downstream because the shared semantic
structure has already been lost.

\textbf{Bridge/search coverage.}
Some required repairs---notably common relational axioms---fall outside the current search operators, while valid pair bridges may be buried in a large candidate frontier. A targeted larger-budget diagnostic recovered 66.67\% of these failures, all from the pair-bridge subset. The remaining cases require bridge schemas or implicit assumptions that the current search procedure does not reliably propose.

\textbf{Gate overacceptance.}
These errors occur when a plausible real-world tendency is promoted to an
exception-free logical rule. Such bridges may sound natural in isolation but
are not valid under the strict entailment required for formal reasoning,
reflecting a semantic calibration error in the Gate.

\section{Extended Experimental Results}
\label{app:extended-results}

Table~\ref{tab:formal-reliability-extended} extends the VPR evaluation in Table~\ref{tab:formal-reliability} with the available
results for the remaining models.

\begin{table}[!ht]\small
    \renewcommand{\arraystretch}{1.1}
    \centering
    \caption{VPR (\%) with additional underlying LLMs. The evaluation set size ($N$) for each dataset is shown below its column header.}
    \label{tab:formal-reliability-extended}
    \setlength{\tabcolsep}{1.9pt}
    \begin{tabular}{llcccccc}
    \toprule
    \textbf{LLM} & \textbf{Method}
    & \makecell{\textbf{FOLIO}\\\textcolor{gray}{$N = 136$}}
    & \makecell{\textbf{ProofWriter}\\\textcolor{gray}{$N = 400$}}
    & \makecell{\textbf{PrOntoQA}\\\textcolor{gray}{$N = 500$}}
    & \makecell{\textbf{ProverQA}\\\textcolor{gray}{$N = 326$}}
    & \makecell{\textbf{EntailmentBank}\\\textcolor{gray}{$N = 340$}}
    & \textbf{Average} \\
    \midrule
    \multirow{3}{*}{\textbf{DeepSeek-V3.2}}
    & LINC      & 56.62 & \textbf{100.00} & \textbf{100.00} & 54.29 & 17.06 & 71.21 \\
    & Logic-LM  & 43.38 & 28.50 & 93.40 & 24.23 & 27.06 & 47.65 \\
    \rowcolor{tabshadow}\cellcolor{white}
    & POGB (Ours) & \textbf{76.47} & 99.75 & \textbf{100.00} & \textbf{75.77} & \textbf{42.35} & \textbf{81.90} \\
    \midrule
    \multirow{3}{*}{\textbf{Qwen3.6-Flash}}
    & LINC      & 61.03 & \textbf{99.75} & 99.40 & 49.39 & 19.71 & 70.92 \\
    & Logic-LM  & 69.12 & 83.75 & 95.80 & 56.75 & 34.71 & 71.15 \\
    \rowcolor{tabshadow}\cellcolor{white}
    & POGB (Ours) & \textbf{77.21} & 99.00 & \textbf{100.00} & \textbf{66.87} & \textbf{58.24} & \textbf{83.25} \\
    \midrule
    \multirow{3}{*}{\textbf{GPT-5.5}}
    & LINC      & 66.91 & \textbf{100.00} & \textbf{100.00} & 58.28 & 54.41 & 80.26 \\
    & Logic-LM  & 66.18 & \textbf{100.00} & \textbf{100.00} & 32.52 & 32.65 & 70.92 \\
    \rowcolor{tabshadow}\cellcolor{white}
    & POGB (Ours) & \textbf{77.94} & \textbf{100.00} & \textbf{100.00} & \textbf{82.21} & \textbf{60.58} & \textbf{86.96} \\
    \bottomrule
    \end{tabular}
\end{table}

\section{Prompts}
\label{app:prompts}

Listing~\ref{lst:autoformalization-prompt} translates natural-language premises
and conclusions into grounding FOL.  Listing~\ref{lst:gate-prompt} evaluate candidate semantic bridges.

\subsection{Prompt for Grounding Autoformalization}
\label{app:autoformalization-prompt}

\begin{lstlisting}[style=prompt,caption={Grounding-autoformalization prompt.},label={lst:autoformalization-prompt}]
Translate every premise and conclusion into first-order logic (FOL).
Ground every formal symbol in the natural-language input.
Read the complete input once before choosing symbols. Return JSON only.

CONTRACT
- Produce exactly one formula for each source sentence.
- Preserve scope, polarity, quantifiers, roles, and anaphora.
- Bind every variable. Use ∀ for generic statements and ∃ for
  local indefinites. Named entities are constants.
- Restricted forms include:
    every R is S:  ∀x (R(x) → S(x))
    some R is S:   ∃x (R(x) ∧ S(x))
- Reuse a predicate only when its meaning, arity, and roles agree.
- Keep argument order fixed. Use ⊕ only for explicit exclusion.
- Do not add background knowledge.

Allowed operators: ∧, ∨, ⊕, ¬, →, ↔, ∀, ∃.

GROUNDING OUTPUT
Return exactly these five top-level keys, in this order:
{
  "constant_table": [
    {"symbol":"...", "type":"...", "nl":"..."}
  ],
  "predicate_table": [
    {"symbol":"...", "arity":1, "arg_types":["..."],
     "template":"{1} is ..."}
  ],
  "premises": [
    {"source_sentence_id":"P1", "sentence":"...", "fol":"..."}
  ],
  "conclusions": [
    {"source_sentence_id":"C1", "sentence":"...", "fol":"..."}
  ],
  "variable_table": [
    {"source_sentence_id":"P1", "symbol":"x",
     "type":"...", "nl":"..."}
  ]
}

The three symbol tables jointly form the grounding table. In
variable_table, source_sentence_id and symbol identify a row;
type and nl are its only semantic fields. Do not add other keys.

ONE-SHOT EXAMPLE
Input:
Premises:
(1) Miroslav Venhoda was a Czech choral conductor who
    specialized in Renaissance and Baroque music.
(2) Any choral conductor is a musician.
(3) Some musicians love music.
(4) Miroslav Venhoda published a book in 1946 called
    Method of Studying Gregorian Chant.
Conclusions:
(1) Miroslav Venhoda loved music.
(2) A Czech person wrote a book in 1946.
(3) No choral conductor specialized in Renaissance.
Source sentence ids:
{"premises":["P1","P2","P3","P4"],
 "conclusions":["C1","C2","C3"]}

Output:
{
  "constant_table": [
    {"symbol":"miroslav", "type":"person",
     "nl":"Miroslav Venhoda"},
    {"symbol":"year1946","type":"year","nl":"1946"},
    ...
  ],
  "predicate_table": [
    {"symbol":"ChoralConductor", "arity":1,
     "arg_types":["person"],
     "template":"{1} is a choral conductor"},
    {"symbol":"Author", "arity":2,
     "arg_types":["person","book"],
     "template":"{1} wrote {2}"},
    ...
  ],
  "premises": [
    {"source_sentence_id":"P2",
     "sentence":"Any choral conductor is a musician.",
     "fol":"∀x (ChoralConductor(x) → Musician(x))"},
    {"source_sentence_id":"P3",
     "sentence":"Some musicians love music.",
     "fol":"∃x (Musician(x) ∧ Love(x,music))"},
    ...
  ],
  "conclusions": [
    {"source_sentence_id":"C2",
     "sentence":"A Czech person wrote a book in 1946.",
     "fol":"∃x (Czech(x) ∧ ...)"},
    {"source_sentence_id":"C3",
     "sentence":"No choral conductor specialized in Renaissance.",
     "fol":"¬∃x (ChoralConductor(x) ∧ ...)"},
    ...
  ],
  "variable_table": [
    {"source_sentence_id":"P2", "symbol":"x",
     "type":"person", "nl":"any choral conductor"},
    {"source_sentence_id":"P3", "symbol":"x",
     "type":"person", "nl":"some musicians"},
    {"source_sentence_id":"C2", "symbol":"x",
     "type":"person", "nl":"a Czech person"},
    {"source_sentence_id":"C2", "symbol":"y",
     "type":"book", "nl":"a book"},
    ...
  ]
}

NOW DO THE TASK
Input:
{INPUT_PREMISES_AND_CONCLUSIONS}

Source sentence ids:
{SOURCE_SENTENCE_IDS_JSON}

Return one JSON object with the five keys above, in that order.
Do not output markdown or explanatory text.
\end{lstlisting}

\subsection{Prompt for Gate}
\label{app:gate-prompt}

\begin{lstlisting}[style=prompt,caption={Candidate bridge Gate prompt.},label={lst:gate-prompt}]
You are the semantic Gate for one localized candidate.

TASK
Assume only the displayed support statement(s). Decide whether they
jointly justify the target under its ordinary-language reading and
widely shared common sense.

This is a directional judgment, not a similarity judgment. Do not
accept merely because the target is plausible, topically related, or
useful for completing a proof.

Natural-language renderings are the semantic authority. Use formal
fields only to audit direction, negation, modality, argument roles,
entity identity, connective scope, and quantifier force.

ACCEPT
Accept when an ordinary reader would judge the displayed relation
true. This includes transparent paraphrase, synonymy, a stable subtype
relation, an unambiguous alias, a conventional semantic relation, or
well-established commonsense causal or functional knowledge.

REJECT
Reject when the relation reverses direction, changes polarity or
modality, swaps entities or roles, introduces unsupported identity,
strengthens the target, or requires an omitted fact. Also reject a
claim that contradicts established common knowledge or has a normal
counterexample under the displayed reading.

UNIVERSAL CLAIMS
If materialized_repair contains ∀, or arbitrary_variables is
present, the relation must hold for every admissible assignment.
A tendency, correlation, typical example, or fact about one named
entity is not enough. Preserve every arbitrary variable throughout.

SCOPE
Judge only this candidate. Do not reconstruct the complete problem,
infer its label, invent missing premises, inspect a proof state, or
reason from residual proof obligations. None of those are provided.

OUTPUT
Use "accept" for a supported relation and "reject" otherwise.
Use "defer" only for genuine linguistic ambiguity.

Candidate:
{"support":"local formula(s)", "target":"target formula",
 "materialized_repair":"proposed implication",
 "support_nl":"local support statement(s)",
 "target_nl":"target statement", "arbitrary_variables":[...]}

Return JSON only:
{"verdict":"accept|reject|defer", "confidence":0.0,
 "reason":"one short sentence"}
\end{lstlisting}

\end{document}